%% file: main.tex
\documentclass{article}
\usepackage{iclr2027_conference,times}

\input{math_commands.tex}

\usepackage{hyperref}
\usepackage{url}
\usepackage{booktabs}
\usepackage{multirow}
\usepackage{graphicx}
\usepackage[table]{xcolor}
\usepackage{wrapfig}
\usepackage{placeins}
\usepackage{needspace}
\usepackage{enumitem}
\newtheorem{proposition}{Proposition}

\title{From Which to When: Multiple Instance Learning for Temporal Localization in Time Series}

\author{Jaehoon Ahn\thanks{Equal contribution.}\phantom{$^{*}$}$^{1}$,
Giyong Moon\footnotemark[1]\phantom{$^{*}$}$^{2}$,
Soonmin Hwang$^{2}$\thanks{Corresponding author.} \\
Dept. of Future Mobility$^{1}$, Dept. of Automotive Engineering$^{2}$, Hanyang University \\
\texttt{\{ssdkswogns, shdragron, soonminh\}@hanyang.ac.kr}
}

\iclrfinalcopy
\begin{document}

\maketitle

\input{sec/0_abstract}
\input{sec/1_introduction}
\input{sec/2_relatedwork}
\input{sec/3_method}
\input{sec/4_experiment}
\input{sec/5_conclusion}

\bibliography{iclr2027_conference}
\bibliographystyle{iclr2027_conference}

\clearpage
\appendix
\input{sec/6_appendix}

\end{document}

%% file: math_commands.tex
\usepackage{amsmath,amsfonts,bm}

\def\eqref#1{equation~\ref{#1}}

\def\1{\bm{1}}

\DeclareMathAlphabet{\mathsfit}{\encodingdefault}{\sfdefault}{m}{sl}
\SetMathAlphabet{\mathsfit}{bold}{\encodingdefault}{\sfdefault}{bx}{n}

%% file: sec/0_abstract.tex
\begin{abstract}
Multiple instance learning (MIL) enables time series classification from annotations that list the classes in a sequence without their temporal locations. We extend MIL for time series from sequence classification to temporal localization, which requires locating each class at the timesteps where it occurs. Knowing which classes occur does not determine when they occur, and we therefore identify two design principles for recovering the latter. Specifically, evidence should be selected sparsely and separately for each class, and instances outside the selected evidence should receive supervision constrained by the bag label. We propose StepMIL, which combines class-wise sparse temporal pooling with Local Soft-Target Propagation (LSTP). The pooling bases each class prediction on a small fraction of timesteps selected for that class. LSTP propagates bag-constrained soft targets between neighboring timesteps, weighted by source reliability and edge affinity, and is used only during training. We evaluate StepMIL on six datasets from human activity recognition, sleep staging and electrocardiography, with bags of up to 90{,}000 instances, against five MIL methods for bag classification. StepMIL improves temporal localization and sequence classification together, attaining the highest instance macro-F1 and Cohen's $\kappa$ on every dataset and the highest bag mAP on five of the six datasets.
\end{abstract}

%% file: sec/1_introduction.tex
\section{Introduction}
\label{sec:intro}

Time series classification (TSC) underlies applications ranging from physiological monitoring to human activity recognition~\citep{IsmailFawaz2019,supratak2017deepsleepnet,hannun2019cardiologist,ordonez2016deep,ronao2016human}. In many of these applications, where each class occurs matters more than which classes a recording contains. A sleep study is read through its hypnogram~\citep{phan2019seqsleepnet,perslev2019utime}, an arrhythmia through the beats at which it appears~\citep{moody2001impact}, and an activity log through the intervals it spans~\citep{reyes2016transition,gu2021survey}. Annotating every timestep, however, is labor-intensive and often ambiguous near state transitions~\citep{rosenberg2013aasm,guillot2020dreem}, whereas annotating which classes a recording contains is inexpensive. Multiple instance learning (MIL) addresses this setting by treating a sequence as a bag of temporal instances trained from bag-level labels~\citep{dietterich1997solving,maron1998framework,carbonneau2018survey}, and recent temporal MIL methods couple this formulation with sequence encoders to obtain timestep-level evidence~\citep{early2024inherently,timemil}.

Bag-level accuracy, however, does not guarantee instance-level attribution~\citep{vanwinckelen2016instance,carbonneau2018survey}. A bag label is satisfied whenever the aggregated score of each present class is high, regardless of which timesteps produce that score. A model can therefore classify a bag correctly while mislabeling most of its timesteps, or even assigning a single class to all of them. Across the models we evaluate, similar bag-level performance coincides with widely different instance-level performance (Section~\ref{sec:experiment:bag-vs-instance}). When a bag contains several co-occurring classes, recognizing which classes are present and locating them in time are thus distinct problems~\citep{zhou2012multi,liu2012key}.

We therefore propose two design principles for locating classes in time from multi-label bag annotations.
\textbf{(C1) Class-wise sparse evidence selection.} A bag label states only that a class occurs somewhere in the sequence, and the evidence for it often occupies a small part of the bag, such as a single heartbeat in a ten-second recording~\citep{moody2001impact}. Pooling that weights every timestep makes the bag score depend on how long a class lasts. Its bag loss also raises the score of each present class at every timestep, including timesteps where that class is absent, which blurs the assignment of classes to timesteps. Pooling should therefore base each class prediction on a small fraction of informative timesteps, selected separately for each class because co-occurring classes are supported by different portions of the sequence.
\textbf{(C2) Bag-constrained supervision of unselected instances.} Evidence sufficient for class presence leaves most instances unconstrained, including instances within the same state as the selected evidence. These instances require supervision whose targets are restricted to the classes observed in the bag.

We instantiate these principles in StepMIL (Sparse Temporal Evidence and Propagation for MIL), which combines class-wise sparse temporal pooling with Local Soft-Target Propagation (LSTP). LSTP provides bag-constrained supervision from neighboring predictions and trains the same evidence head as the bag objective. Propagation is used only during training. Controlled ablations show that LSTP improves average instance-level performance while largely preserving bag-level performance. Our contributions are as follows.

\begin{itemize}[leftmargin=15pt, topsep=0pt, itemsep=1pt]
    \item \textbf{From sequence classification to temporal localization.} We study MIL for time series as temporal localization under multi-label bag supervision, and articulate two design principles for this setting, class-wise sparse selection (C1) and bag-constrained supervision of unselected instances (C2). We state formally that a bag label does not determine the labels of its instances (Proposition~\ref{prop:identifiability}). We also show empirically that models with similar bag-level performance differ widely in instance-level performance (Section~\ref{sec:experiment:bag-vs-instance}, Figure~\ref{fig:bag-vs-instance}).
    \item \textbf{A method that follows both principles.} In StepMIL, class-wise sparse temporal pooling and LSTP share one evidence head and require only multi-label bag annotations, and LSTP adds no inference cost.
    \item \textbf{A controlled comparison across domains.} We compare against MIL methods for bag classification under a shared encoder and protocol. The evaluation covers six datasets from human activity recognition, sleep staging and electrocardiography, with sampling periods from 2.8 to 40\,ms and bags of 750 to 90{,}000 instances (Figure~\ref{fig:dataset-map}).
    \item \textbf{Consistent instance-level gains.} Against all five baselines, StepMIL attains the highest mean instance macro-F1 and $\kappa$ on every dataset and the highest mean bag mAP on five of the six datasets. A paired test supports the improvement on average over the datasets (Appendix~\ref{app:paired}).
\end{itemize}

%% file: sec/2_relatedwork.tex
\section{Related Work}
\label{sec:relatedwork}

\paragraph{Time series classification.}
Deep learning methods for time series classification (TSC) assign a sequence-level class label to an input time series~\citep{IsmailFawaz2019,inceptiontime}. These methods primarily optimize sequence-level objectives, without explicit supervision of class assignments at individual timesteps. Fully supervised temporal segmentation methods produce timestep-level predictions using densely annotated training sequences~\citep{perslev2019utime,farha2019mstcn,gaugel2023prectime}.

\paragraph{Multiple instance learning.}
Multiple instance learning (MIL) learns from bag-level labels while individual instance labels remain unobserved~\citep{dietterich1997solving,maron1998framework,weidmann2003twolevel,amores2013survey}. Neural MIL aggregates instance representations or scores through max and mean pooling~\citep{wang2018revisiting}, attention mechanisms~\citep{ilse2018attention}, or additive contributions~\citep{javed2022additive}. Related weak supervision appears in other domains where sequence-level labels supervise temporally localized predictions, including weakly labeled sound event detection~\citep{mcfee2018adaptive,wang2019comparison}, weakly supervised temporal action localization (WS-TAL)~\citep{paul2018wtalc,lee2020basnet,lee2021um,qu2021acmnet,yun2024issf} and set-supervised action segmentation in video~\citep{richard2018actionsets,li2020scv,fayyaz2020sct}. These settings share our form of supervision but operate on audio or on features of pretrained video models~\citep{carreira2017i3d}. Graph-based approaches additionally model dependencies among instances~\citep{zhou2009non_iid,tu2019gnn}. The distinction between bag-level classification and instance-level prediction is established in the MIL literature~\citep{carbonneau2018survey,liu2012key}. The classical binary formulation concerns the presence of a target class, whereas our setting requires temporal assignments for multiple co-occurring classes.

\paragraph{MIL for time series.}
MILLET~\citep{early2024inherently} and TimeMIL~\citep{timemil} adapt MIL to TSC through conjunctive and transformer-based pooling, respectively. Their temporal outputs primarily support the interpretation of sequence-level predictions and are examined through perturbation analyses, synthetic class signatures, or attention visualizations. Our study treats per-timestep class assignment as an explicit prediction objective and evaluates these assignments against dense reference annotations under multi-label bag supervision.

%% file: sec/3_method.tex
\input{fig/Main_fig}
\section{Method}
\label{sec:method}

As illustrated in Figure~\ref{fig:overall_architecture}, StepMIL uses complementary objectives for evidence selection and instance learning. Class-wise sparse temporal pooling constructs bag predictions from selected temporal evidence, while LSTP uses local relationships to supervise instance predictions throughout the sequence.

\subsection{Problem Formulation}
\label{sec:method:setup}

Let $X=(x_1,\ldots,x_T)$, with $x_t\in\mathbb{R}^{d_x}$, denote a time series whose instances correspond to individual sampling times. The observed label is a multi-hot vector $y\in\{0,1\}^{C}$, where $y_c=1$ indicates that class $c$ occurs in the sequence. We assume a single class per timestep, $\ell_t\in\{1,\ldots,C\}$, but these timestep labels are unobserved. The set of bag-present classes is $\mathcal{Y}^{+}=\{c\mid y_c=1\}$. Training uses only $y$ to learn bag-level class presence and instance-level class predictions.

\subsection{Shared Class Evidence}
\label{sec:method:evidence}

A temporal encoder produces contextualized representations $z_t=f_{\theta}(X)_t\in\mathbb{R}^{D}$. A shared cosine head maps each representation to class evidence scores:
\begin{equation}
    s_{t,c}=\beta\frac{z_t^{\top}\bar{w}_c}{\lVert z_t\rVert_2}+b_c,\qquad \bar{w}_c=\frac{w_c}{\lVert w_c\rVert_2},
    \label{eq:method:evidence_score}
\end{equation}
where $\bar{w}_c$ is the learnable direction of class $c$, obtained by normalizing a weight vector $w_c$. Cosine similarity measures the directional alignment between $z_t$ and $\bar{w}_c$, allowing class compatibility to be evaluated independently of feature magnitude. Since cosine similarity has a bounded range, the positive scalar $\beta$ expands it into discriminative logits and controls the sharpness of class predictions and confidence estimates. The class-specific bias $b_c$ adjusts the evidence offset to account for differences in class prevalence and decision thresholds. The resulting score matrix $S=[s_{t,c}]\in\mathbb{R}^{T\times C}$ is shared by bag aggregation, soft-target construction, and instance prediction. Consequently, bag supervision and LSTP optimize the same evidence head in a common class space.

\subsection{Class-Wise Sparse Temporal Pooling}
\label{sec:method:classwise_pool}

Bag annotations specify class presence without identifying the temporal locations or extent of discriminative evidence. We use class-wise sparse temporal pooling, which averages the $k$ highest scores of each class, to accommodate both class-dependent temporal support and sparse evidence:
\begin{equation}
    \mathcal{K}_c=\operatorname{TopK}_{t}(s_{t,c},k),
    \qquad
    \hat{s}_c=\frac{1}{k}\sum_{t\in\mathcal{K}_c}s_{t,c},
    \label{eq:method:bag_logit}
\end{equation}
where $\mathcal{K}_c$ contains the indices of the $k$ highest scores for class $c$, and the selection budget $k$ satisfies $1\leq k\leq T$. Classes select their supporting instances independently, and their selected sets may overlap. Bag logits are supervised with binary cross-entropy:
\begin{equation}
    \hat{y}_c=\sigma(\hat{s}_c),
    \qquad
    \mathcal{L}_{\mathrm{bag}}
    =\frac{1}{C}\sum_{c=1}^{C}
    \operatorname{BCE}\!\left(\hat{y}_c,y_c\right),
    \label{eq:method:bag_loss}
\end{equation}
where $\sigma$ denotes the sigmoid function.

\paragraph{Class-specific evidence allocation.}
Independent selection allows bag supervision to act on different temporal supports for different classes. Many MIL pooling operators instead share one temporal weight across all classes, including attention-based MIL~\citep{ilse2018attention}, additive MIL~\citep{javed2022additive} and conjunctive pooling~\citep{early2024inherently}. As a representative case of such operators, we consider shared score aggregation $\hat{s}_c=\sum_t a_t s_{t,c}$, where $a_t\geq0$ is shared across classes. For each pooling rule, let $\delta_c=(\hat{y}_c-y_c)/C$ denote its bag-logit gradient. Holding the shared weights fixed along the direct aggregation pathway gives
\begin{equation}
    \left.
    \frac{\partial\mathcal{L}_{\mathrm{bag}}}{\partial s_{t,c}}
    \right|_{\mathrm{direct}}
    =a_t\delta_c.
    \label{eq:method:shared_score_gradient}
\end{equation}
The direct score-gradient vectors across timesteps are therefore nonnegative scalar multiples of the same bag-error vector. When classes co-occur, their negative $\delta_c$ values favor increasing all present-class scores at every timestep with $a_t>0$ through this pathway. For the class-wise operator in Eq.~\ref{eq:method:bag_logit}, wherever the selected sets remain unchanged,
\begin{equation}
    \frac{\partial\mathcal{L}_{\mathrm{bag}}}{\partial s_{t,c}}
    =\frac{1}{k}\mathbf{1}\{t\in\mathcal{K}_c\}\delta_c.
    \label{eq:method:classwise_score_gradient}
\end{equation}
Different selected sets thus permit class-dependent temporal allocation of supervision through the score-aggregation pathway.

\paragraph{Concentrating sparse class evidence.}
The selected set in Eq.~\ref{eq:method:bag_logit} concentrates bag prediction on high-scoring observations for each class. To illustrate the effect of this aggregation, suppose $n_c$ timesteps provide a high score $u_c$ for class $c$, while the remaining $T-n_c$ timesteps have a lower score $v_c<u_c$. The quantity $n_c$ counts observations with strong class evidence, which may occupy only part of the interval associated with that class. Since the selected set contains $\min\{k,n_c\}$ high-scoring observations, Eq.~\ref{eq:method:bag_logit} and mean pooling give
\begin{equation}
    \begin{aligned}
        \hat{s}_c^{\mathrm{mean}}
        &=v_c+\frac{n_c}{T}(u_c-v_c),\\
        \hat{s}_c
        &=v_c+\frac{\min\{k,n_c\}}{k}(u_c-v_c).
    \end{aligned}
    \label{eq:method:evidence_density}
\end{equation}
When $n_c\geq k$, the selected set contains only high-scoring observations, and $\hat{s}_c=u_c$ regardless of how long the class persists. When $n_c<k$, the selected set necessarily includes $k-n_c$ lower-scoring observations, and strong evidence receives weight $n_c/k$. Mean pooling assigns it $n_c/T$, which is smaller whenever $k<T$. Class-wise sparse temporal pooling therefore mitigates rather than eliminates the dilution of classes shorter than the selection budget, while still combining evidence across the selected set.

\subsection{Bag Supervision and Instance Labels}
\label{sec:method:identifiability}

By Eq.~\ref{eq:method:classwise_score_gradient}, class-wise sparse temporal pooling updates only the scores in $\mathcal{K}_c$, which directs bag supervision to the strongest evidence for each class. Instances outside the selected sets therefore receive no bag gradient. The limitation is not specific to this operator. A bag label does not determine the labels of its instances, and no pooling operator can therefore supervise every instance from the bag label alone. Let $m=|\mathcal{Y}^{+}|$ and call an instance labeling $\ell\in(\mathcal{Y}^{+})^{T}$ \emph{consistent} with $y$ if every class in $\mathcal{Y}^{+}$ occurs in $\ell$ at least once.
\begin{proposition}\label{prop:identifiability}
Let $2\leq m\leq T$. For every instance prediction $\hat{\ell}\in\{1,\ldots,C\}^{T}$, there exists a labeling $\ell$ consistent with $y$ such that $\hat{\ell}_t=\ell_t$ holds for at most $m$ of the $T$ timesteps.
\end{proposition}
Every consistent labeling yields the same bag label, so bag supervision alone cannot guarantee instance accuracy above $m/T$, regardless of the pooling operator (Appendix~\ref{app:identifiability}). Instance labels must therefore be recovered from structure beyond the bag label. Temporal continuity provides such structure, since neighboring timesteps within a state tend to share its class. We therefore complement the bag objective with local supervision that exploits this continuity and reaches instances outside the selected sets.

\subsection{Local Soft-Target Propagation}
\label{sec:method:lstp}

Local Soft-Target Propagation (LSTP) implements principle C2 through temporal continuity. Neighboring timesteps within a state tend to share its class. The bag-constrained prediction at one timestep can therefore serve as a target for its neighbors. Not every prediction, however, is reliable enough to propagate, and not every neighbor belongs to the same state. LSTP therefore propagates targets through two gates. A source reliability gate determines how much each prediction may propagate, and an edge affinity gate weakens propagation between dissimilar neighbors, which are likely to lie on opposite sides of a state transition.

\paragraph{Bag-constrained targets.}
For $m=|\mathcal{Y}^{+}|\geq1$, initial instance-level targets are restricted to the classes observed in the bag,
\begin{equation}
    q_{t,c}^{(0)}
    =\frac{\mathbf{1}\{c\in\mathcal{Y}^{+}\}\exp(s_{t,c}/\tau_q)}
    {\sum_{u\in\mathcal{Y}^{+}}\exp(s_{t,u}/\tau_q)},
    \label{eq:method:initial_target}
\end{equation}
where $\tau_q>0$.

\paragraph{Source reliability gate.}
We take certainty about a bag-present class as the criterion for a reliable source. A prediction spread over several present classes is uncertain and carries little information for its neighbors. The source reliability gate therefore quantifies the certainty of the initial target through its normalized entropy,
\begin{equation}
    r_t=
    \begin{cases}
        1-\dfrac{H(q_t^{(0)})}{\log m}, & m>1,\\[4pt]
        1, & m=1,
    \end{cases}
    \label{eq:method:source_gate}
\end{equation}
where $H(q)=-\sum_{c\in\mathcal{Y}^{+}}q_c\log q_c$ is the entropy over the bag-present classes.

\paragraph{Edge affinity gate.}
Adjacent timesteps near a state transition may belong to different classes, and their representations then tend to differ. Feature similarity therefore indicates whether two neighbors share a state, without requiring state boundaries to be predicted explicitly. The edge affinity gate weights the edge from timestep $j$ to timestep $t$ by
\begin{equation}
    e_{j,t}=\frac{1+\cos(z_j,z_t)}{2},
    \qquad e_{t,t}=1.
    \label{eq:method:affinity}
\end{equation}

\paragraph{Propagation.}
Let $\mathcal{N}_t=\{t-1,t,t+1\}\cap\{1,\ldots,T\}$. Each timestep aggregates the initial targets of itself and its neighbors, weighting each source by its reliability and each edge by its affinity,
\begin{equation}
    \mu_t=\sum_{j\in\mathcal{N}_t}r_je_{j,t},
    \qquad
    \bar{q}_t=\operatorname{sg}\!\left[
        \frac{\sum_{j\in\mathcal{N}_t}r_je_{j,t}q_j^{(0)}}
        {\mu_t+\epsilon}
    \right],
    \label{eq:method:propagated_target}
\end{equation}
where $\epsilon>0$ provides numerical stability and $\operatorname{sg}$ denotes stop-gradient. The self-term keeps the contribution of the timestep's own prediction, and reliable neighbors with similar representations add evidence to it. Each target is then weighted by its incoming mass and by its own concentration among the bag-present classes,
\begin{equation}
    \omega_t=\operatorname{sg}\!\left[\mu_t\,\bar{r}_t\right],
    \qquad
    \bar{r}_t=
    \begin{cases}
        1-\dfrac{H(\bar{q}_t)}{\log m}, & m>1,\\[4pt]
        1, & m=1,
    \end{cases}
    \label{eq:method:target_weight}
\end{equation}
and a target that remains split among the present classes after propagation therefore contributes less, even when both gates are disabled.

\paragraph{Objective.}
The instance predictor normalizes scores over all classes, $p_{t,c}=\operatorname{softmax}_{c}(s_{t,c}/\tau_p)$ with $\tau_p>0$, and LSTP supervises it with the weighted cross-entropy
\begin{equation}
    \mathcal{L}_{\mathrm{LSTP}}
    =-\frac{\sum_{t=1}^{T}\omega_t
        \sum_{c=1}^{C}\bar{q}_{t,c}\log p_{t,c}}
        {\sum_{t=1}^{T}\omega_t+\epsilon}.
    \label{eq:method:lstp_loss}
\end{equation}

\subsection{Training and Inference}
\label{sec:method:training}

The overall objective combines the bag loss with LSTP,
\begin{equation}
    \mathcal{L}
    =\mathcal{L}_{\mathrm{bag}}
    +\lambda_{\mathrm{LSTP}}\mathcal{L}_{\mathrm{LSTP}}.
    \label{eq:method:total_loss}
\end{equation}
We use $\lambda_{\mathrm{LSTP}}=0.5$ and average the objective over training bags. The bag loss trains evidence selection for class presence, while LSTP supplies local instance supervision, including at timesteps outside the selected sets (Appendix~\ref{app:identifiability}). At inference, bag probabilities are $\hat{y}_c$ and instance labels are $\hat{\ell}_t=\arg\max_c p_{t,c}$, both computed from the evidence head alone.

%% file: fig/Main_fig.tex
\begin{figure*}[t]
\centering
\includegraphics[width=\textwidth]{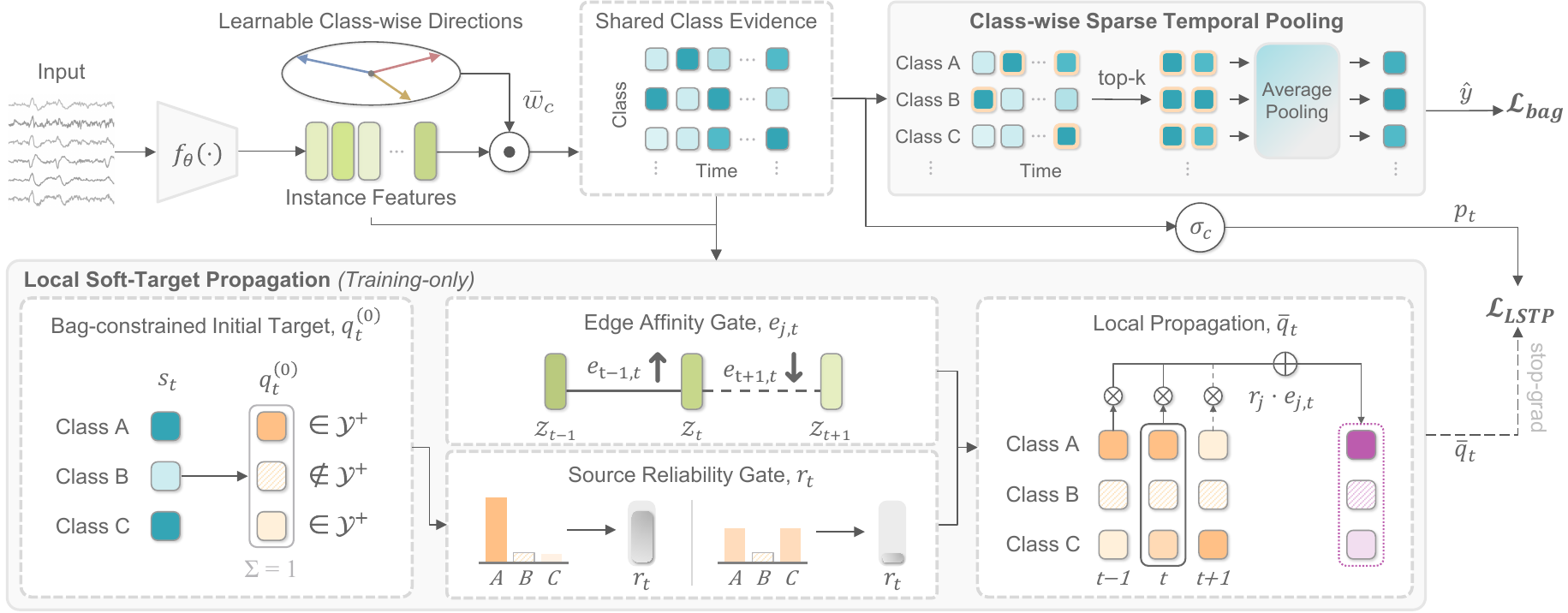}
\caption{Overall architecture of StepMIL.}
\label{fig:overall_architecture}
\end{figure*}

%% file: sec/4_experiment.tex
\section{Experiments}
\label{sec:experiment}

We evaluate timestep-level class prediction using only bag-level annotations for training. All methods use the same data splits, training budgets, checkpoint-selection criterion, and encoder architecture, providing a controlled comparison of aggregation and supervision mechanisms.

\subsection{Experimental Setup}
\label{sec:experiment:setup}

\begin{wrapfigure}{r}{0.27\textwidth}
\vspace{-14pt}
\centering
\includegraphics[width=0.27\textwidth]{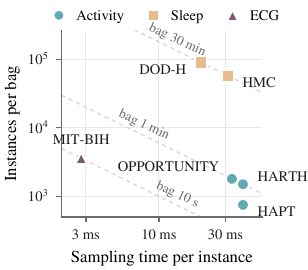}
\vspace{-16pt}
\caption{Temporal scales of the six benchmarks.}
\label{fig:dataset-map}
\vspace{-10pt}
\end{wrapfigure}

\paragraph{Datasets.}
We evaluate six datasets from human activity recognition (\textsc{Opportunity}~\citep{chavarriaga2013opportunity}, \textsc{Harth}~\citep{logacjov2021harth}, \textsc{Hapt}~\citep{reyes2016transition}), sleep staging (\textsc{Dod-H}~\citep{guillot2020dreem}, \textsc{Hmc}~\citep{alvarez2021inter}), and electrocardiography (\textsc{Mit-Bih}~\citep{moody2001impact,goldberger2000physionet}). The benchmarks span a broad range of temporal scales (Figure~\ref{fig:dataset-map}). For each dataset, bags are fixed-length windows, instances correspond to individual sampling times, and bag labels identify the classes present within each window. Timestep annotations are reserved for evaluation. Appendix~\ref{app:datasets} details the datasets, data splits, bag construction, and treatment of background timesteps. Table~\ref{tab:app-datasets} lists the per-dataset settings.

\paragraph{Baselines.}
We compare StepMIL with five MIL baselines for bag-level classification: MI-Net~\citep{wang2018revisiting}, attention-based MIL (ABMIL)~\citep{ilse2018attention}, Additive MIL~\citep{javed2022additive}, MILLET~\citep{early2024inherently}, and TimeMIL~\citep{timemil}. All methods use the same InceptionTime encoder architecture~\citep{inceptiontime}. Appendix~\ref{app:baselines} specifies how instance-level predictions are obtained for each method.

\paragraph{Evaluation metrics.}
We report mean average precision (bag mAP) for bag-level classification and accuracy, macro-F1, and Cohen's $\kappa$ for instance-level predictions $\hat{\ell}_t$ (Section~\ref{sec:method:training}). Cohen's $\kappa$ adjusts observed agreement for chance agreement under the predicted and reference class distributions. On \textsc{Mit-Bih}, approximately 90\% of timesteps belong to the normal class; consistently predicting this class therefore yields high accuracy but $\kappa=0$. Macro-F1 and $\kappa$ consequently serve as the primary instance-level metrics. For \textsc{Opportunity} and \textsc{Hapt}, accuracy (fg acc) and $\kappa$ are computed over foreground classes (Appendix~\ref{app:metrics}).

\paragraph{Implementation details.}
All models are trained for 300 epochs using AdamW with Lookahead. Batch sizes are dataset-specific and identical across methods within each dataset. We retain the checkpoint with the highest validation bag mAP, ensuring that neither optimization nor checkpoint selection uses timestep annotations. For StepMIL, we set $k=\lceil 0.125\,T\rceil$ and $\lambda_{\mathrm{LSTP}}=0.5$. We report means and standard deviations over three random seeds, except on \textsc{Opportunity}, where statistics are computed over all 12 fold--seed models. On \textsc{Dod-H}, scores are averaged over the five scorers within each seed before calculating the mean and standard deviation across seeds. Appendix~\ref{app:implementation} provides the complete hyperparameter settings.

\input{table/main_table}

\subsection{Comparison with Baselines}
\label{sec:experiment:main}

Table~\ref{tab:main-comparison} reports performance at the bag and instance levels. Bag mAP assesses bag-level class recognition, whereas instance accuracy, macro-F1, and Cohen's $\kappa$ evaluate instance-level class assignments. Macro-F1 weights classes equally regardless of their frequency, while $\kappa$ adjusts for chance agreement under the predicted and reference class distributions.

 StepMIL achieves the highest score in 23 of the 24 dataset--metric comparisons. Its average rank among the six evaluated methods is $1.13$, compared with $3.29$ for ABMIL, the best-ranked baseline. On every dataset, the mean instance macro-F1 and the mean $\kappa$ of StepMIL are higher than those of all five baselines. A paired test over the six datasets supports the improvement (Appendix~\ref{app:paired}). StepMIL also improves bag mAP over the strongest baseline on five of the six datasets, by up to $0.048$ on \textsc{Harth}. Its gains are thus largest in temporal class assignment, while it also strengthens bag-level class recognition.

The improvement is particularly pronounced in Cohen's $\kappa$. On \textsc{Dod-H}, $\kappa$ increases from $0.166$ to $0.318$. On \textsc{Mit-Bih}, where approximately 90\% of timesteps belong to the normal class, StepMIL achieves $\kappa=0.269$, compared with $0.062$ for the strongest baseline. StepMIL obtains this gain although the ventricular and fusion-beat intervals in \textsc{Mit-Bih} can be shorter than the selection budget $k$. The selection budget specifies the number of observations aggregated for bag prediction and imposes no explicit minimum duration on predicted class intervals. Appendices~\ref{app:wstal}, \ref{app:related-settings}, and~\ref{app:dense} present additional comparisons with WS-TAL methods adapted to time series, set-supervised action segmentation methods, and dense supervision, respectively.

\subsection{Bag-Level versus Instance-Level Performance}
\label{sec:experiment:bag-vs-instance}

\begin{figure*}[t]
\centering
\includegraphics[width=\textwidth]{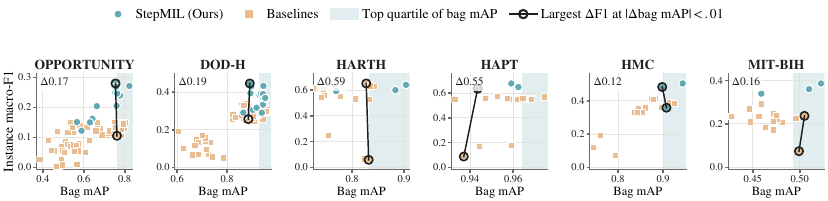}
\caption{Relationship between bag mAP and instance macro-F1. Each point represents one trained model.}
\label{fig:bag-vs-instance}
\end{figure*}

Bag-level supervision can admit multiple instance labelings consistent with the same bag annotation (Proposition~\ref{prop:identifiability}). We therefore examine empirically whether bag-level performance reflects instance-level performance. Figure~\ref{fig:bag-vs-instance} shows that models with comparable bag mAP can exhibit substantially different instance-level performance. Among model pairs with an absolute bag mAP difference below $0.01$, the maximum instance macro-F1 difference within each dataset ranges from $0.12$ to $0.59$. This discrepancy supports evaluating instance-level predictions directly, alongside bag-level class recognition.

StepMIL combines class-specific evidence selection with local instance supervision. Class-wise sparse temporal pooling restricts the direct bag-loss gradient to the selected support of each class (Eq.~\ref{eq:method:classwise_score_gradient}), while LSTP extends auxiliary supervision to timesteps outside these supports (C2). Accordingly, StepMIL achieves the highest mean instance macro-F1 on all six datasets and the highest mean bag mAP on five (Table~\ref{tab:main-comparison}).

\subsection{Qualitative Analysis}
\label{sec:experiment:qualitative}

\begin{figure*}[t]
\centering
\includegraphics[width=\textwidth]{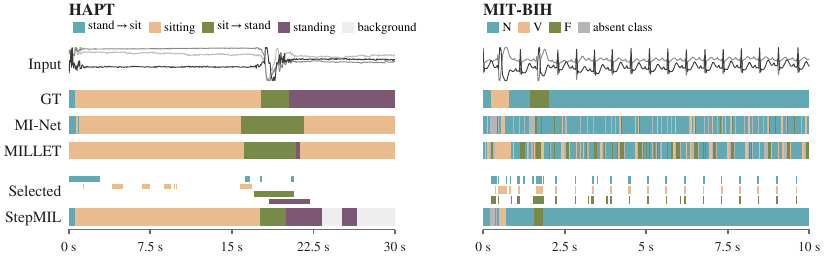}
\caption{Instance-level predictions for test bags from \textsc{Hapt} and \textsc{Mit-Bih}. GT denotes ground-truth labels, and the narrow bands indicate the timesteps selected for each bag-present class. Additional examples are provided in Appendix~\ref{app:qualitative}.}
\label{fig:qualitative}
\end{figure*}

Figure~\ref{fig:qualitative} presents instance predictions alongside the input signals and class-specific temporal selections. Class-wise selection concentrates on characteristic signal patterns, including the orientation change associated with sit-to-stand in \textsc{Hapt} and the widened complexes associated with ventricular and fusion beats in \textsc{Mit-Bih}.

\needspace{15\baselineskip}%
\begin{wrapfigure}{r}{0.4\textwidth}
\vspace{-10pt}
\centering
\includegraphics[width=\linewidth]{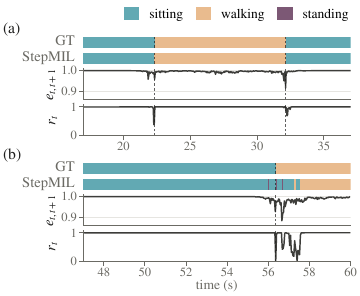}
\vspace{-10pt}
\caption{LSTP gates on \textsc{Harth} test bags. Dashed lines mark transitions.}
\label{fig:gate-weights}
\vspace{-8pt}
\end{wrapfigure}
Temporal selection and instance classification involve distinct score comparisons. Class-wise sparse temporal pooling ranks timesteps for a given class, whereas instance prediction compares class scores at each timestep. A timestep selected for one class may therefore be assigned to another class with a higher score. On \textsc{Mit-Bih}, the ventricular and fusion intervals contain fewer than $k$ timesteps, and the selected sets therefore extend to other beats. These additional timesteps nevertheless retain their correct instance predictions. LSTP supervises them with targets from neighbors whose predictions favor the normal class. It thus complements class-wise sparse temporal pooling with local soft-target supervision across the sequence, including at unselected timesteps. The largely unselected sitting interval in \textsc{Hapt} is recovered as a contiguous segment. The baselines, in contrast, omit brief states or fragment their predictions. Figure~\ref{fig:gate-weights} shows the LSTP gates on \textsc{Harth} test bags. The source reliability $r_t$ decreases at annotated transitions, where the prediction is divided between adjacent activities, thereby down-weighting targets propagated across them.

\subsection{Ablation Studies}
\label{sec:experiment:ablation}

Each ablation modifies a single element of StepMIL under the same protocol. Tables~\ref{tab:ablation-pooling} and~\ref{tab:ablation-components} report averages over the six datasets, and Appendix~\ref{app:ablation} defines each variant and reports additional ablations on the selection budget $k$ and the propagation neighborhood of LSTP.

\input{table/ablation_tables}

\paragraph{Class-wise sparse selection (C1).}
Table~\ref{tab:ablation-pooling} isolates the aggregation operator while keeping LSTP fixed. Class-wise sparse temporal pooling achieves the best average on all three metrics. Class-wise softmax pooling attains the same bag mAP but a macro-F1 lower by $0.099$, because normalized weights distribute each class over timesteps that provide little evidence for it. Both conjunctive variants yield lower values on every metric. These results indicate that class-specific weighting alone is insufficient and that the most effective variant combines class-wise and sparse allocation.

\paragraph{Bag-constrained local supervision (C2).}
Table~\ref{tab:ablation-components} examines the contribution of LSTP on top of class-wise sparse temporal pooling. Pooling alone yields a bag mAP comparable to that of StepMIL but the lowest instance-level performance, since unselected instances receive no direct supervision. Bag-constrained targets account for a large part of the improvement. Propagating them without gates ($r_j=e_{j,t}=1$) increases macro-F1 from $0.401$ to $0.423$, consistent with C2, but reduces bag mAP below that of pooling alone ($0.794$ compared with $0.804$). With the source reliability gate $r$ enabled, removing the neighbors ($\mathcal{N}_t=\{t\}$) lowers macro-F1 from $0.428$ to $0.417$, indicating that propagation between adjacent timesteps contributes beyond per-timestep targets. Enabling either gate alone does not restore bag mAP ($0.793$ and $0.790$). With both gates enabled, StepMIL achieves the best average on all three metrics, improving accuracy by $0.086$ and macro-F1 by $0.042$ over pooling alone and increasing bag mAP to $0.809$.

%% file: table/main_table.tex
\providecommand{\stdfont}[1]{{\scriptsize #1}}
\providecommand{\ms}[2]{#1\,\stdfont{$\pm$#2}}
\providecommand{\bms}[2]{\textbf{#1}\,\stdfont{$\pm$#2}}
\providecommand{\ums}[2]{\underline{#1}\,\stdfont{$\pm$#2}}
\providecommand{\run}{$\cdots$}
\providecommand{\notm}{---}

\begin{table*}[t]
\centering
\caption{%
  Bag- and instance-level performance against MIL baselines for bag classification. Every cell is the mean\,$\pm$\,standard deviation over three seeds, taken over all 12 fold--seed models on \textsc{Opportunity} and over seed-level averages of the five scorers on \textsc{Dod-H}. \textbf{Bold} marks the best value in a column and
  \underline{underline} the second-best.}
\label{tab:main-comparison}
\setlength{\tabcolsep}{3.2pt}
\renewcommand{\arraystretch}{1.15}
\footnotesize

\resizebox{\textwidth}{!}{%
\begin{tabular}{l cccc cccc cccc}
\toprule
\multirow{2}{*}{Method}
  & \multicolumn{4}{c}{OPPORTUNITY}
  & \multicolumn{4}{c}{DOD-H}
  & \multicolumn{4}{c}{HARTH} \\
\cmidrule(lr){2-5}\cmidrule(lr){6-9}\cmidrule(lr){10-13}
  & bag mAP & fg acc & inst mF1 & $\kappa$
  & bag mAP & inst acc & inst mF1 & $\kappa$
  & bag mAP & inst acc & inst mF1 & $\kappa$ \\
\midrule
MI-Net \tiny{2018}
  & \ms{.638}{.143} & \ums{.310}{.045} & \ms{.113}{.030} & \ums{.250}{.044}
  & \ms{.894}{.002} & \ums{.349}{.006} & \ums{.301}{.006} & \ums{.166}{.006}
  & \ums{.804}{.049} & \ms{.844}{.013} & \ms{.567}{.048} & \ms{.787}{.020} \\
ABMIL \tiny{2018}
  & \ums{.674}{.100} & \ms{.293}{.039} & \ums{.115}{.028} & \ms{.234}{.042}
  & \ms{.897}{.009} & \ms{.334}{.013} & \ms{.286}{.007} & \ms{.145}{.010}
  & \ms{.794}{.036} & \ms{.882}{.016} & \ms{.597}{.044} & \ms{.835}{.032} \\
Additive MIL \tiny{2022}
  & \ms{.650}{.129} & \ms{.284}{.077} & \ms{.111}{.037} & \ms{.225}{.076}
  & \ums{.902}{.005} & \ms{.331}{.005} & \ms{.289}{.005} & \ms{.150}{.006}
  & \ms{.767}{.053} & \ums{.887}{.010} & \ums{.601}{.056} & \ums{.842}{.018} \\
MILLET \tiny{2024}
  & \ms{.666}{.119} & \ms{.286}{.046} & \ms{.112}{.028} & \ms{.228}{.047}
  & \ms{.894}{.006} & \ms{.335}{.016} & \ms{.287}{.008} & \ms{.148}{.011}
  & \ms{.799}{.049} & \ms{.876}{.011} & \ms{.586}{.050} & \ms{.827}{.027} \\
TimeMIL \tiny{2024}
  & \ms{.521}{.061} & \ms{.111}{.068} & \ms{.031}{.023} & \ms{.027}{.040}
  & \ms{.696}{.010} & \ms{.267}{.067} & \ms{.112}{.003} & \ms{.001}{.002}
  & \ms{.803}{.042} & \ms{.308}{.283} & \ms{.123}{.106} & \ms{.169}{.308} \\
\midrule
\textbf{StepMIL (Ours)}
  & \bms{.707}{.084} & \bms{.349}{.075} & \bms{.213}{.055} & \bms{.297}{.071}
  & \bms{.924}{.006} & \bms{.573}{.013} & \bms{.368}{.011} & \bms{.318}{.014}
  & \bms{.852}{.072} & \bms{.899}{.010} & \bms{.611}{.026} & \bms{.856}{.032} \\
\bottomrule
\end{tabular}
}
\vspace{2.2mm}

\resizebox{\textwidth}{!}{%
\begin{tabular}{l cccc cccc cccc}
\toprule
\multirow{2}{*}{Method}
  & \multicolumn{4}{c}{HAPT}
  & \multicolumn{4}{c}{HMC}
  & \multicolumn{4}{c}{MIT-BIH} \\
\cmidrule(lr){2-5}\cmidrule(lr){6-9}\cmidrule(lr){10-13}
  & bag mAP & fg acc & inst mF1 & $\kappa$
  & bag mAP & inst acc & inst mF1 & $\kappa$
  & bag mAP & inst acc & inst mF1 & $\kappa$ \\
\midrule
MI-Net \tiny{2018}
  & \ms{.954}{.018} & \ms{.786}{.012} & \ms{.548}{.006} & \ms{.751}{.014}
  & \ms{.876}{.032} & \ms{.367}{.027} & \ms{.359}{.030} & \ms{.207}{.039}
  & \ms{.459}{.013} & \ms{.614}{.103} & \ums{.269}{.022} & \ums{.062}{.013} \\
ABMIL \tiny{2018}
  & \bms{.965}{.009} & \ums{.803}{.012} & \ums{.561}{.008} & \ums{.771}{.014}
  & \ums{.882}{.041} & \ms{.389}{.058} & \ms{.374}{.041} & \ms{.229}{.066}
  & \ms{.464}{.008} & \ms{.365}{.108} & \ms{.197}{.034} & \ms{.032}{.010} \\
Additive MIL \tiny{2022}
  & \ms{.958}{.005} & \ms{.793}{.026} & \ms{.556}{.013} & \ms{.759}{.030}
  & \ms{.870}{.030} & \ms{.386}{.063} & \ms{.369}{.043} & \ms{.225}{.073}
  & \ms{.465}{.016} & \ms{.405}{.007} & \ms{.214}{.007} & \ms{.031}{.006} \\
MILLET \tiny{2024}
  & \ums{.961}{.012} & \ms{.802}{.018} & \ms{.554}{.004} & \ms{.770}{.021}
  & \ms{.876}{.028} & \ums{.402}{.054} & \ums{.378}{.033} & \ums{.245}{.059}
  & \ms{.468}{.036} & \ms{.450}{.047} & \ms{.222}{.014} & \ms{.042}{.004} \\
TimeMIL \tiny{2024}
  & \ms{.947}{.011} & \ms{.325}{.139} & \ms{.146}{.051} & \ms{.207}{.153}
  & \ms{.767}{.025} & \ms{.223}{.012} & \ms{.127}{.059} & \ms{.020}{.018}
  & \ums{.493}{.016} & \ums{.649}{.435} & \ms{.183}{.094} & \ms{.001}{.002} \\
\midrule
\textbf{StepMIL (Ours)}
  & \ms{.955}{.010} & \bms{.880}{.016} & \bms{.655}{.022} & \bms{.860}{.019}
  & \bms{.916}{.024} & \bms{.494}{.033} & \bms{.449}{.079} & \bms{.327}{.057}
  & \bms{.497}{.034} & \bms{.864}{.045} & \bms{.362}{.023} & \bms{.269}{.020} \\
\bottomrule
\end{tabular}
}
\end{table*}

%% file: table/ablation_tables.tex
\providecommand{\stdfont}[1]{{\scriptsize #1}}
\providecommand{\ams}[2]{#1\,\stdfont{$\pm$#2}}
\providecommand{\abms}[2]{\textbf{#1}\,\stdfont{$\pm$#2}}
\begin{table}[t]
\centering
\small
\caption{Bag-pooling ablation (C1). LSTP is fixed and only the pooling changes. Cells are the mean\,$\pm$\,standard deviation over three seeds.}
\label{tab:ablation-pooling}
\begin{tabular}{l ccc}
\toprule
Bag pooling & bag mAP & acc & inst mF1 \\
\midrule
Shared conjunctive (MILLET-style) & \ams{.754}{.004} & \ams{.657}{.013} & \ams{.415}{.011} \\
Class-wise conjunctive & \ams{.727}{.011} & \ams{.641}{.020} & \ams{.333}{.014} \\
Class-wise softmax & \abms{.809}{.013} & \ams{.646}{.010} & \ams{.344}{.009} \\
\midrule
\textbf{Class-wise sparse temporal (StepMIL)} & \abms{.809}{.017} & \abms{.677}{.016} & \abms{.443}{.018} \\
\bottomrule
\end{tabular}

\vspace{8pt}
\caption{Component ablation (C2). Rows below the first add LSTP to class-wise sparse temporal pooling in different configurations. Cells are the mean\,$\pm$\,standard deviation over three seeds.}
\label{tab:ablation-components}
\begin{tabular}{l ccc}
\toprule
Variant & bag mAP & acc & inst mF1 \\
\midrule
Class-wise sparse temporal pooling only & \ams{.804}{.005} & \ams{.591}{.017} & \ams{.401}{.014} \\
\quad + LSTP without gates & \ams{.794}{.011} & \ams{.660}{.011} & \ams{.423}{.011} \\
\quad + LSTP with $r$, without neighbors & \ams{.784}{.006} & \ams{.665}{.004} & \ams{.417}{.003} \\
\quad + LSTP with $r$ & \ams{.793}{.007} & \ams{.664}{.018} & \ams{.428}{.002} \\
\quad + LSTP with $e$ & \ams{.790}{.012} & \ams{.668}{.013} & \ams{.421}{.018} \\
\midrule
\textbf{StepMIL} (LSTP with $r$ and $e$) & \abms{.809}{.017} & \abms{.677}{.016} & \abms{.443}{.018} \\
\bottomrule
\end{tabular}
\end{table}

%% file: sec/5_conclusion.tex
\section{Conclusion}
\label{sec:conclusion}

We studied temporal MIL, in which per-timestep class assignments are learned from sequence-level class-presence annotations. Bag labels alone do not determine instance-level assignments (Proposition~\ref{prop:identifiability}). Empirically, models with comparable bag mAP differ widely in instance macro-F1 (Section~\ref{sec:experiment:bag-vs-instance}, Figure~\ref{fig:bag-vs-instance}). Bag-level performance therefore does not reveal how well a model locates classes in time. StepMIL instantiates two complementary design principles, class-wise sparse evidence selection and bag-constrained supervision of unselected instances. Class-wise sparse temporal pooling bases each class prediction on its own supporting timesteps, and LSTP extends bag-constrained supervision to every timestep without additional inference cost. Across activity, sleep and cardiac recordings, this combination improves temporal class assignment over MIL methods for bag classification while also strengthening bag-level recognition, and the ablations indicate that both principles contribute. These results suggest that locating classes in time from class-presence labels requires identifying where the evidence for each class lies and supervising the instances that this evidence leaves unconstrained.

\paragraph{Limitations.}
Our evaluation is restricted to time series, and we have not examined whether the approach extends to other modalities. LSTP also propagates targets only between adjacent timesteps. This local design satisfies design principle C2 by supervising every instance with bag-constrained targets, and propagating supervision effectively over wider temporal windows is left for future work.

\subsection*{Reproducibility Statement}
Section~\ref{sec:experiment:setup} describes the datasets, splits, baselines, evaluation metrics and training protocol, and Appendix~\ref{app:implementation} lists every hyperparameter together with the per-dataset window, stride and batch settings. All methods share one encoder, training budget and checkpoint-selection procedure, and no timestep annotation is used for training or checkpoint selection. Appendix~\ref{app:baselines} specifies how instance-level predictions are obtained for each baseline.

\subsection*{AI use statement}
In this work, we used generative AI tools to assist with baseline adaptations and experimental scripting, and to draft and edit parts of the manuscript. We have reviewed all AI-assisted work, and the authors take full responsibility for the content of this paper.

%% file: sec/6_appendix.tex
\makeatletter
\@ifundefined{proposition}{\newtheorem{proposition}{Proposition}}{}
\makeatother

\section{Instance Labels Under Bag Supervision}
\label{app:identifiability}

This section proves Proposition~\ref{prop:identifiability}, discusses its scope, and gives the gradient that LSTP passes to instance scores.

\paragraph{Proof of Proposition~\ref{prop:identifiability}.}
Enumerate $\mathcal{Y}^{+}=\{c_1,\ldots,c_m\}$, choose $m$ distinct timesteps $t_1,\ldots,t_m$ and set $\ell_{t_i}=c_i$. Every class in $\mathcal{Y}^{+}$ then occurs in $\ell$. Hence $\ell$ is consistent with $y$, and $\hat{\ell}$ and $\ell$ can agree on at most these $m$ timesteps. At every other timestep, set $\ell_t$ to any class in $\mathcal{Y}^{+}\setminus\{\hat{\ell}_t\}$, which is nonempty because $m\geq2$; $\hat{\ell}$ and $\ell$ disagree there. \hfill$\square$

\paragraph{Scope.}
A learner observes only the input $X$ and the bag label, and both are identical under every consistent labeling. Proposition~\ref{prop:identifiability} therefore implies that bag supervision alone cannot guarantee any instance accuracy above $m/T$, even for a predictor whose bag predictions are perfect. The statement does not depend on the pooling operator. In particular, time-aware pooling, which makes the bag prediction sensitive to the temporal order of the inputs~\citep{timemil}, improves how order informs the bag label but does not determine which consistent labeling a model recovers. Recovering instance labels thus relies on inductive biases beyond the bag label, such as the encoder and temporal continuity, which LSTP exploits explicitly.

\paragraph{Gradient of the LSTP objective.}
Eq.~\ref{eq:method:classwise_score_gradient} gives the bag gradient, which is zero outside $\mathcal{K}_c$. Since $\bar{q}_t$ and $\omega_t$ are held fixed, the LSTP objective in Eq.~\ref{eq:method:lstp_loss} gives
\begin{equation}
    \frac{\partial\mathcal{L}_{\mathrm{LSTP}}}{\partial s_{t,c}}
    =\frac{\omega_t}{\tau_p\bigl(\sum_{u}\omega_u+\epsilon\bigr)}\bigl(p_{t,c}-\bar{q}_{t,c}\bigr),
\end{equation}
which is nonzero at every timestep with $\omega_t>0$ whose prediction differs from its target, whether or not the timestep is selected. Bag supervision thus locates the evidence for each class, and LSTP extends the resulting predictions to the remaining instances.

\FloatBarrier
\section{Datasets}
\label{app:datasets}

\textsc{Opportunity} (gestures track) comprises 17 gesture classes and unannotated background (NULL) recorded from 113 body-worn sensor channels at 30\,Hz, with bags spanning 60\,s (1{,}800 timesteps) and four leave-one-subject-out folds.
The gesture labels are read from the single mid-level annotation track of the dataset (\texttt{ML\_Both\_Arms}). DeepConvLSTM~\citep{ordonez2016deep} uses the same track and the same 113 sensor channels. This track stores one label per sample, either one of the 17 gestures or NULL. Two gestures therefore never share a timestep, and the single-class assumption of Section~\ref{sec:method:setup} holds by construction. The separate low-level tracks of the left and the right arm are not used. Unlike DeepConvLSTM, we treat NULL as background rather than as an eighteenth class, and we evaluate with leave-one-subject-out folds.
\textsc{Harth} (12 activities, two tri-axial accelerometers) and \textsc{Hapt} (six basic activities, six postural transitions, with unlabeled segments treated as background) are downsampled from 50 to 25\,Hz, with bags of 60\,s and 30\,s, respectively.
\textsc{Dod-H} is a sleep-staging benchmark of 25 polysomnography recordings scored independently by five experts. Following its evaluation protocol, we train on the annotations of a single scorer and evaluate against the consensus of the remaining four, repeating this procedure for each scorer. \textsc{Hmc} is a second sleep-staging dataset annotated by a single scorer.
For both sleep datasets, a bag covers 60 scoring epochs (30\,min) and an instance is a single signal sample rather than a 30\,s epoch, yielding 90{,}000 instances per bag for \textsc{Dod-H} at 50\,Hz and 57{,}600 for \textsc{Hmc} at 32\,Hz. The model therefore receives no epoch grid indicating where stage transitions may occur.
\textsc{Mit-Bih} contains the four AAMI heartbeat classes (N, S, V, F) in 10\,s bags of raw 360\,Hz electrocardiogram signal under the inter-patient DS1/DS2 split~\citep{dechazal2004automatic}. The database annotates each beat at its R-peak, and we label every sample with the class of the beat whose segment contains it, placing segment boundaries at the midpoints between consecutive R-peaks. Its ventricular and fusion beats typically span fewer timesteps than the selection budget $k$. This dataset therefore also tests the regime in which a class is shorter than $k$ and class-wise sparse temporal pooling necessarily averages in lower-scoring timesteps (Section~\ref{sec:method:classwise_pool}).
As Figure~\ref{fig:dataset-map} shows, the datasets cover sampling periods from 2.8 to 40\,ms, bags of 750 to 90{,}000 instances, and bag durations from 10\,s to 30\,min. They also differ substantially in temporal structure. A 30\,min sleep bag contains 6.6 (\textsc{Dod-H}) to 9.3 (\textsc{Hmc}) stage transitions on average, whereas the median \textsc{Mit-Bih} bag contains a single class and its ventricular and fusion beats last less than one second.
Table~\ref{tab:app-datasets} lists the sampling rate after decimation, the resolution of the reference annotation, the bag length, the training stride and the test split of each dataset.

\paragraph{Background timesteps.}
On \textsc{Opportunity} (NULL) and \textsc{Hapt} (unlabeled segments), background is not a class of the label space. It is excluded from the label space. A bag label therefore lists only the foreground classes occurring in the window, $m=|\mathcal{Y}^{+}|$ counts foreground classes, and a window that contains only background has an empty label. The evaluation, in contrast, counts background as one additional category in macro-F1 and excludes it from the foreground accuracy and $\kappa$ (Appendix~\ref{app:metrics}). Background covers 72\% of the test timesteps on \textsc{Opportunity} and 24\% on \textsc{Hapt}, and 19\% and 4\% of the training bags contain no foreground class. During training, a bag with $m=0$ contributes only the bag loss, which lowers every class score, and no LSTP term, since the bag-constrained target (Eq.~\ref{eq:method:initial_target}) is undefined without a present class. In a bag with $m\geq1$, LSTP has no background target: background timesteps receive soft targets over the present classes, weighted down when the prediction is split among them. At inference, a timestep is predicted as background when no class probability $\sigma(s_{t,c})$ reaches $0.5$ and as $\arg\max_c s_{t,c}$ otherwise. The same fixed threshold is applied to every method without an explicit background output; BaS-Net, ACM-Net and ISSF, which predict a background class, use their own background decision instead. The foreground accuracy and $\kappa$ (Appendix~\ref{app:metrics}) do not depend on this threshold.

\FloatBarrier
\section{Evaluation Metrics}
\label{app:metrics}

Instance-level metrics are computed for each trained model over all test timesteps, pooled across bags, and then aggregated across seeds, folds and scorers as described in Section~\ref{sec:experiment:setup}. Let $N$ be the number of evaluated timesteps and $n_{ab}$ the number of timesteps whose true label is $a$ and predicted label is $b$, with row sums $n_{a\cdot}$ and column sums $n_{\cdot b}$. Cohen's $\kappa$ is
\begin{equation}
    \kappa=\frac{p_o-p_e}{1-p_e},
    \qquad
    p_o=\frac{1}{N}\sum_{c}n_{cc},
    \qquad
    p_e=\frac{1}{N^{2}}\sum_{c}n_{c\cdot}\,n_{\cdot c}.
\end{equation}
Here $p_o$ is the accuracy, and $p_e$ is the accuracy expected if predictions were drawn independently of the true labels with the same class frequencies. Perfect agreement gives $\kappa=1$, chance-level agreement gives $\kappa=0$, and $\kappa<0$ indicates agreement below chance. A model that assigns one class to every timestep has $p_o=p_e$ and therefore $\kappa=0$, however frequent that class is.
Macro-F1 is the unweighted mean of the per-class F1 scores over the $C$ classes of the label space. On \textsc{Opportunity} and \textsc{Hapt}, background is not one of these classes (Appendix~\ref{app:datasets}). The reference annotation nevertheless marks it, and the evaluation counts it as one additional category. On these two datasets, macro-F1 is computed over all test timesteps and averages the F1 scores of the $C$ foreground classes and of the background category. Its denominator is therefore $C+1$, which is 18 on \textsc{Opportunity} and 13 on \textsc{Hapt}. The foreground accuracy and $\kappa$ on these two datasets exclude background. They are computed on the timesteps whose true label is a foreground class, with each prediction taken as the highest-scoring foreground class, and their class set is therefore the $C$ foreground classes. Bag mAP is the mean over classes of the average precision of the bag scores.

\FloatBarrier
\section{Implementation Details}
\label{app:implementation}

Table~\ref{tab:app-hyperparameters} lists the settings shared by all datasets and separates those that apply to StepMIL alone, and Table~\ref{tab:app-datasets} the per-dataset bag construction. Every method in Section~\ref{sec:experiment} uses the same training budget, checkpoint-selection rule and batch size on a given dataset. All methods use the encoder of Table~\ref{tab:app-hyperparameters}, and all methods except the WS-TAL baselines use its optimizer. TimeMIL also uses its warm-up, which lasts 20 epochs. The baseline heads keep the architectures of their public code. On the 128-dimensional encoder features, MI-Net applies a linear instance classifier. ABMIL, Additive MIL and MILLET add an attention branch with one hidden layer of 8 units. The TimeMIL head consists of two Nystr\"om attention layers, each with 8 heads of dimension 16 and 64 landmarks, and a classifier with one hidden layer of 128 units. Appendix~\ref{app:wstal} gives the hidden widths of the WS-TAL heads. No hyperparameter of any baseline was tuned, and validation bag mAP is used only for checkpoint selection, in the same way for every method. Test bags never overlap, and no class reweighting or resampling is applied. Each model is trained on a single NVIDIA RTX A6000 GPU (48\,GB).

\paragraph{Instance-level read-out.}
Every method, including ours, labels timestep $t$ with the argmax over classes of its per-timestep class score (Appendix~\ref{app:baselines}). For every method except TimeMIL, whose bag score comes from a class token, this score is the per-timestep term that the method's own bag score aggregates over time. Background on \textsc{Opportunity} and \textsc{Hapt} is decided as described in Appendix~\ref{app:datasets}. We apply this rule to all methods for three reasons. First, the WS-TAL methods natively output temporal proposals, obtained by thresholding their class activation sequences, in most methods at several levels merged by non-maximum suppression, and evaluated by detection mAP at temporal IoU thresholds. These proposals may overlap and assign several classes to one timestep. Converting them into one label per timestep would therefore require choices that the original methods do not specify. Second, their thresholds were set on video benchmarks, and adapting them to our datasets would require timestep annotations, which our protocol uses for neither training nor model selection. Third, a single read-out makes the comparison depend only on the learned class scores. No threshold enters the foreground accuracy and $\kappa$, nor any metric on the datasets without background.

\begin{table}[!htbp]
\centering
\caption{Hyperparameters, identical across datasets. The upper block applies to StepMIL and the MIL baselines of Table~\ref{tab:main-comparison}, and the lower block to StepMIL alone.}
\label{tab:app-hyperparameters}
\small
\begin{tabular}{ll}
\toprule
Setting & Value \\
\midrule
\multicolumn{2}{l}{\textit{StepMIL and the MIL baselines}} \\
Encoder & InceptionTime, two Inception blocks, 32 filters per branch ($D=128$) \\
Dropout on encoder features & 0 \\
Optimizer & AdamW with Lookahead \\
Learning rate / weight decay & $5\times10^{-3}$ / $10^{-4}$ \\
Gradient clipping & 2.0 (global norm) \\
Training epochs & 300 \\
Checkpoint selection & every 5 epochs from epoch 20; validation bag mAP, ties by bag macro-F1 \\
\midrule
\multicolumn{2}{l}{\textit{StepMIL only}} \\
Cosine head scale $\beta$ & learnable (softplus), initialized to 10 \\
Class bias $b_c$ & learnable \\
Temperatures $\tau_q$, $\tau_p$ & 1 (the scale is carried by $\beta$) \\
Stability constant $\epsilon$ & $10^{-8}$ \\
Selection budget $k$ & $\lceil 0.125\,T\rceil$ \\
LSTP weight $\lambda_{\mathrm{LSTP}}$ & 0.5 \\
\bottomrule
\end{tabular}
\end{table}

\begin{table}[!htbp]
\centering
\caption{Per-dataset settings. Bag length is given in instances and in time; instances are single sampling times after decimation. Label res.\ is the resolution of the reference annotation.}
\label{tab:app-datasets}
\small
\setlength{\tabcolsep}{4pt}
\resizebox{\ifdim\width>\linewidth\linewidth\else\width\fi}{!}{%
\begin{tabular}{lccccccl}
\toprule
Dataset & Rate (Hz) & Label res. & Classes & Bag length & Train stride & Batch & Test split \\
\midrule
\textsc{Opportunity} & 30 & sample (33\,ms) & 17 + bg & 1{,}800 (60\,s) & 1{,}800 & 8 & one subject per fold (4 folds) \\
\textsc{Dod-H} & $250\rightarrow50$ & epoch (30\,s) & 5 & 90{,}000 (30\,min) & 90{,}000 & 4 & 5 recordings \\
\textsc{Harth} & $50\rightarrow25$ & sample (40\,ms) & 12 & 1{,}500 (60\,s) & 750 & 48 & 4 subjects \\
\textsc{Hapt} & $50\rightarrow25$ & sample (40\,ms) & 12 + bg & 750 (30\,s) & 375 & 96 & official 9 test subjects \\
\textsc{Hmc} & $256\rightarrow32$ & epoch (30\,s) & 5 & 57{,}600 (30\,min) & 57{,}600 & 8 & 8 recordings \\
\textsc{Mit-Bih} & 360 & beat ($\approx$0.76\,s) & 4 & 3{,}600 (10\,s) & 1{,}800 & 32 & DS2 (inter-patient) \\
\bottomrule
\end{tabular}}
\end{table}

\FloatBarrier
\section{Baseline Details}
\label{app:baselines}

The MIL and WS-TAL baselines share the encoder of Table~\ref{tab:app-hyperparameters}. For every baseline, the instance-level label at timestep $t$ is the argmax over classes of a per-timestep class score, as for the proposed model.
\textbf{MI-Net} applies an instance classifier to every timestep and averages the resulting logits into the bag logit; the instance logits serve as instance scores.
\textbf{Additive MIL} scales each timestep's representation by its attention weight before the instance classifier and averages the resulting logits; these per-timestep logits serve as instance scores. \textbf{MILLET} classifies unscaled representations and weights the logits by attention during pooling; we use the logits prior to this weighting.
\textbf{ABMIL} computes one attention weight $a_t$ per timestep and applies a linear classifier $(w_c,b_c)$ to the average of the attention-scaled representations. Its bag logit for class $c$ therefore decomposes over time as $\frac{1}{T}\sum_t(a_t\,w_c^{\top}\tilde{z}_t+b_c)$, where $\tilde{z}_t$ is the representation after positional encoding, and we use the per-timestep term $a_t\,w_c^{\top}\tilde{z}_t+b_c$ as its instance score. The attention weight alone would assign every class the same score.
\textbf{TimeMIL} uses its released head, a class token followed by wavelet positional encoding and two Nystr\"om transformer layers, trained with a 20-epoch warm-up; instance scores are obtained by applying its classification head to the output instance tokens.

\FloatBarrier
\section{Additional Comparison with WS-TAL Methods}
\label{app:wstal}

Weakly supervised temporal action localization (WS-TAL) methods localize actions in untrimmed videos from video-level labels and operate on snippet features of pretrained video backbones. Applying them to time series requires modifications that the published methods do not include. We replace the video features by the features of our shared encoder, reduce the width of their hidden layers, and read per-timestep class scores from their class activation sequences (Appendix~\ref{app:implementation}) instead of the temporal proposals they natively output. Because these modifications depart from the published methods, we report this comparison as an additional experiment rather than as a main baseline. Table~\ref{tab:wstal-comparison} reports the results. Among these five methods and StepMIL, StepMIL attains the best value in 23 of the 24 columns and an average rank of 1.04 against 2.54 for the strongest WS-TAL method (W-TALC). On \textsc{Mit-Bih}, W-TALC attains an instance macro-F1 of $.327$, above the best MIL method for bag classification ($.269$, MI-Net), and StepMIL attains $.362$.

\input{table/wstal_table}

\paragraph{Setup.}
W-TALC, BaS-Net, UM, ACM-Net and ISSF are ported from the authors' public code and keep their released layers, losses, top-$k$ ratios and loss weights. Only the input changes, from I3D snippet features ($D=2048$) to the features of the shared encoder ($D=128$), and the 2048-wide hidden layers of the heads are reduced to 512 in BaS-Net, UM and ISSF so that the longest bags fit in memory. In W-TALC and ACM-Net, the hidden width equals the feature dimension as in their public code, and is therefore 128. Each method is applied at every sampling time, and its class activation sequence over the $C$ foreground classes serves as instance scores. BaS-Net, ACM-Net and ISSF also model an explicit background class, whose decision is used on datasets with a background label. BaS-Net trains this class in two branches with opposite targets. Its suppression branch, used at test time, is trained to give background zero probability. On these datasets, we therefore read both the class and the background decision of BaS-Net from its base branch, where background is a target in every bag. These methods keep their released optimizers (Adam with learning rate $10^{-4}$, or $5\times10^{-5}$ for ISSF, and their released weight decay), because under the optimizer of Table~\ref{tab:app-hyperparameters} BaS-Net stops improving and UM diverges. The training budget, batch size, splits, seeds and checkpoint selection are those of all other methods. ISSF forms an attention matrix between every timestep and its salient snippets, whose cost grows quadratically with the bag length and is prohibitive on \textsc{Dod-H}, \textsc{Hmc} and \textsc{Mit-Bih}. ISSF is therefore not evaluated on these three datasets.

\paragraph{Behavior of the WS-TAL heads.}
These heads were designed for untrimmed videos in which a few action instances are separated by background. Their video-level objectives normalize the label over the classes present and fit a softmax over classes to the pooled activations, a target that class scores varying little over time can meet. Such scores assign every timestep of a bag the same class, which is correct only for single-class bags. The failures therefore concentrate on \textsc{Opportunity}, \textsc{Dod-H} and \textsc{Hmc}, whose bags contain 4.8, 3.1 and 3.2 classes on average, against 1.4 to 2.3 on the other datasets.
\textbf{BaS-Net} predicts a single class at every timestep on \textsc{Dod-H} and \textsc{Hmc} ($\kappa=0$).
\textbf{ACM-Net} leaves 13 of 17 classes unpredicted on \textsc{Opportunity}, 3 of 5 on \textsc{Dod-H} and 4 of 5 on \textsc{Hmc}, and predicts background at 97\% of \textsc{Opportunity} and 80\% of \textsc{Hapt} timesteps, whose true background rates are 72\% and 24\%.
\textbf{UM} treats the $T/4$ timesteps with the smallest feature magnitude as background and trains their class distribution toward uniform. On the four datasets without a background label, these timesteps belong to real classes, and UM's $\kappa$ stays at or below $.21$ on every dataset.
\textbf{W-TALC} has no background model and adds a co-activity loss between bags that share a class. It attains the highest instance macro-F1 among the WS-TAL heads on five of the six datasets, and BaS-Net attains the highest on \textsc{Opportunity}. \textbf{ISSF} ranks second on \textsc{Harth} and \textsc{Hapt} and third on \textsc{Opportunity}.

\FloatBarrier
\section{Related Weakly Supervised Settings}
\label{app:related-settings}

\paragraph{Weakly labeled sound event detection.}
Weakly labeled sound event detection (SED) also learns frame-level predictions from clip-level multi-labels~\citep{mcfee2018adaptive,wang2019comparison,turpault2019sound}. SED models aggregate frame-level probabilities with MIL pooling functions such as max, average, linear softmax, softmax and attention pooling~\citep{wang2019comparison}, and the class-wise softmax pooling of Table~\ref{tab:ablation-pooling} belongs to this family. Complete SED systems also contain components designed for audio, such as spectrogram front-ends and event-level post-processing, which we do not evaluate.

\paragraph{Set-supervised action segmentation.}
Set-supervised action segmentation learns frame-level action labels from the unordered set of actions in each video~\citep{richard2018actionsets,li2020scv,fayyaz2020sct}, the same form of supervision as our bag labels. These methods were developed for procedural video represented by features of pretrained video models, whereas we predict a class at every sampling time of sensor and physiological signals.
We port two of these methods, Action Sets~\citep{richard2018actionsets} and SCT~\citep{fayyaz2020sct}, from their public code onto the shared encoder. Their layers, losses and inference follow the released code wherever our setting allows, and the training budget, batch size, splits, seeds and checkpoint selection are those of Table~\ref{tab:main-comparison}. Action Sets labels the timesteps by the Viterbi decoding of its length model and grammar, and SCT by its frame-level class probabilities. Table~\ref{tab:app-setsup} reports the results. Both methods have lower instance macro-F1 and $\kappa$ than StepMIL on all six datasets. SCT has $\kappa$ below $0.1$ on four datasets and assigns one class to more than 97\% of the timesteps on \textsc{Dod-H}, \textsc{Hmc} and \textsc{Mit-Bih}. Its higher accuracy on \textsc{Mit-Bih} comes from predicting the majority class (N) at most timesteps.

\begin{table}[!htbp]
\centering
\caption{Set-supervised action segmentation methods ported to the shared encoder, and StepMIL. Every cell is the mean\,$\pm$\,standard deviation over runs, aggregated as in Table~\ref{tab:main-comparison}. Accuracy and $\kappa$ are the foreground variants on \textsc{Opportunity} and \textsc{Hapt}. \textbf{Bold} marks the best of the three on each dataset.}
\label{tab:app-setsup}
\small
\begin{tabular}{l l cccc}
\toprule
Dataset & Method & bag mAP & acc & mF1 & $\kappa$ \\
\midrule
\textsc{Opportunity} & Action Sets & \ms{.554}{.121} & \ms{.121}{.052} & \ms{.067}{.012} & \ms{.062}{.041} \\
 & SCT & \ms{.416}{.035} & \ms{.165}{.048} & \ms{.036}{.007} & \ms{.091}{.036} \\
 & StepMIL & \bms{.707}{.084} & \bms{.349}{.075} & \bms{.213}{.055} & \bms{.297}{.071} \\
\textsc{Dod-H} & Action Sets & \ms{.842}{.004} & \ms{.376}{.024} & \ms{.336}{.017} & \ms{.247}{.020} \\
 & SCT & \ms{.715}{.015} & \ms{.197}{.026} & \ms{.067}{.004} & \ms{.005}{.009} \\
 & StepMIL & \bms{.924}{.006} & \bms{.573}{.013} & \bms{.368}{.011} & \bms{.318}{.014} \\
\textsc{Harth} & Action Sets & \ms{.726}{.055} & \ms{.710}{.018} & \ms{.404}{.011} & \ms{.618}{.021} \\
 & SCT & \ms{.684}{.033} & \ms{.716}{.037} & \ms{.379}{.007} & \ms{.610}{.040} \\
 & StepMIL & \bms{.852}{.072} & \bms{.899}{.010} & \bms{.611}{.026} & \bms{.856}{.032} \\
\textsc{Hapt} & Action Sets & \ms{.926}{.016} & \ms{.605}{.011} & \ms{.474}{.002} & \ms{.555}{.011} \\
 & SCT & \ms{.897}{.018} & \ms{.524}{.163} & \ms{.268}{.087} & \ms{.448}{.184} \\
 & StepMIL & \bms{.955}{.010} & \bms{.880}{.016} & \bms{.655}{.022} & \bms{.860}{.019} \\
\textsc{Hmc} & Action Sets & \ms{.859}{.048} & \ms{.405}{.050} & \ms{.353}{.012} & \ms{.274}{.061} \\
 & SCT & \ms{.714}{.048} & \ms{.267}{.122} & \ms{.083}{.033} & \ms{.000}{.000} \\
 & StepMIL & \bms{.916}{.024} & \bms{.494}{.033} & \bms{.449}{.079} & \bms{.327}{.057} \\
\textsc{Mit-Bih} & Action Sets & \ms{.428}{.003} & \ms{.417}{.186} & \ms{.183}{.061} & \ms{.038}{.015} \\
 & SCT & \ms{.453}{.017} & \bms{.885}{.012} & \ms{.248}{.008} & \ms{.015}{.012} \\
 & StepMIL & \bms{.497}{.034} & \ms{.864}{.045} & \bms{.362}{.023} & \bms{.269}{.020} \\
\bottomrule
\end{tabular}
\end{table}

\FloatBarrier
\section{Ablation Details}
\label{app:ablation}

Both ablations keep every setting of the main experiments and report the unweighted average over the six datasets of the per-dataset means in Table~\ref{tab:main-comparison}. The accuracy column is fg acc on \textsc{Opportunity} and \textsc{Hapt} and inst acc elsewhere.

\paragraph{Bag pooling (Table~\ref{tab:ablation-pooling}).}
LSTP with both gates and $\lambda_{\mathrm{LSTP}}=0.5$ is fixed, and only the operator that aggregates the class scores $s_{t,c}$ into $\hat{s}_c$ changes. Shared conjunctive pooling computes $\hat{s}_c=\mathrm{mean}_t(a_t s_{t,c})$ with one sigmoid gate $a_t=\sigma(\mathrm{MLP}(z_t))$ shared by all classes, as in MILLET~\citep{early2024inherently}. Class-wise conjunctive pooling replaces this gate by a per-class gate $a_{t,c}=\sigma(Uz_t)$. Class-wise softmax pooling computes $\hat{s}_c=\sum_t\mathrm{softmax}_t(s_{t,c})\,s_{t,c}$. Class-wise sparse temporal pooling is Eq.~\ref{eq:method:bag_logit}.

\paragraph{Components (Table~\ref{tab:ablation-components}).}
The first row trains class-wise sparse temporal pooling with the bag loss alone. LSTP without gates sets $r_j=e_{j,t}=1$. Each target then averages the soft distributions of a timestep and its two neighbors, while the loss retains the target-confidence weight $\omega_t=\mu_t\bar{r}_t$ (Eq.~\ref{eq:method:target_weight}). The row without neighbors enables the gate $r$ but sets $\mathcal{N}_t=\{t\}$, and each timestep is thus supervised only by its own bag-constrained target. The next two rows enable only the source reliability gate $r$ or only the edge affinity gate $e$, and the last row enables both.

\begin{figure}[!htbp]
\centering
\includegraphics[width=\textwidth]{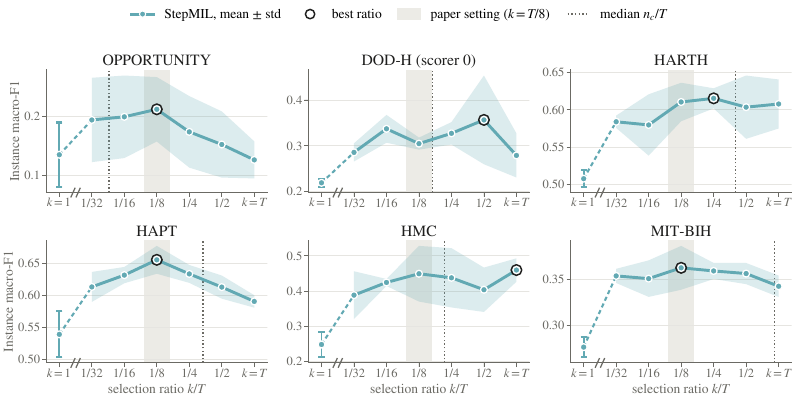}
\caption{Instance macro-F1 of StepMIL against the selection ratio $k/T$. Markers and lines show the mean over runs, and the band shows $\pm1$ standard deviation. The circle marks the best ratio on each dataset, the shaded column the setting of the paper ($k=\lceil T/8\rceil$) and the dotted line the median length of a class relative to its bag. \textsc{Dod-H} uses the bags labeled by one scorer.}
\label{fig:app-ksweep}
\end{figure}

\paragraph{Selection budget.}
Figure~\ref{fig:app-ksweep} varies the selection budget $k$ of Eq.~\ref{eq:method:bag_logit} over seven values, from $k=1$ (class-wise max pooling) to $k=T$ (class-wise mean pooling), and keeps every other setting of StepMIL. On \textsc{Dod-H}, this experiment uses the bags labeled by one of the five scorers, and its values therefore differ from Table~\ref{tab:main-comparison}. Averaged over the six datasets, instance macro-F1 is highest at $k=T/8$ ($.432$) and stays within $.012$ of this value from $k=T/16$ to $k=T/4$. The selection budget $k=T/8$ is the configuration of StepMIL, whose average is $.443$ in Tables~\ref{tab:ablation-pooling} and~\ref{tab:ablation-components}. The two averages differ only through \textsc{Dod-H}, where the macro-F1 is $.305$ with one scorer and $.368$ over the five scorers. The other five datasets contribute identical values. On \textsc{Harth} and \textsc{Mit-Bih}, whose classes are long, it changes little between $k=T/32$ and $k=T$. On \textsc{Opportunity} and \textsc{Hapt}, whose classes are short, it decreases as $k$ grows beyond $T/8$. The smallest selection budget $k=1$ gives the lowest average ($.321$). Table~\ref{tab:app-nc} reports the length of each class relative to its bag, which bounds $n_c$ in Eq.~\ref{eq:method:evidence_density} from above, and the fraction of (bag, class) pairs in which the class is shorter than $k$.

\begin{table}[!htbp]
\centering
\caption{Length of a class relative to its bag, an upper bound of $n_c/T$, and fraction of (bag, class) pairs in which the class is shorter than $k$. Test bags of the first split (seed 0, fold 0 on \textsc{Opportunity}, one scorer on \textsc{Dod-H}).}
\label{tab:app-nc}
\small
\begin{tabular}{l r ccc ccccc}
\toprule
& & \multicolumn{3}{c}{class length$/T$} & \multicolumn{5}{c}{fraction with class length $<k$} \\
\cmidrule(lr){3-5}\cmidrule(lr){6-10}
Dataset & $T$ & median & 10\% & 90\% & $T/32$ & $T/16$ & $T/8$ & $T/4$ & $T/2$ \\
\midrule
\textsc{Opportunity} & 1{,}800 & .045 & .029 & .086 & .13 & .80 & .95 & .98 & 1.0 \\
\textsc{Dod-H} & 90{,}000 & .17 & .017 & .82 & .11 & .27 & .44 & .56 & .76 \\
\textsc{Harth} & 1{,}500 & .40 & .039 & 1.0 & .08 & .16 & .27 & .42 & .55 \\
\textsc{Hapt} & 750 & .34 & .083 & .66 & .03 & .06 & .23 & .40 & .79 \\
\textsc{Hmc} & 57{,}600 & .22 & .033 & .72 & .06 & .17 & .33 & .53 & .76 \\
\textsc{Mit-Bih} & 3{,}600 & .91 & .094 & 1.0 & .01 & .04 & .13 & .21 & .30 \\
\bottomrule
\end{tabular}
\end{table}

\begin{figure}[!htbp]
\centering
\includegraphics[width=\textwidth]{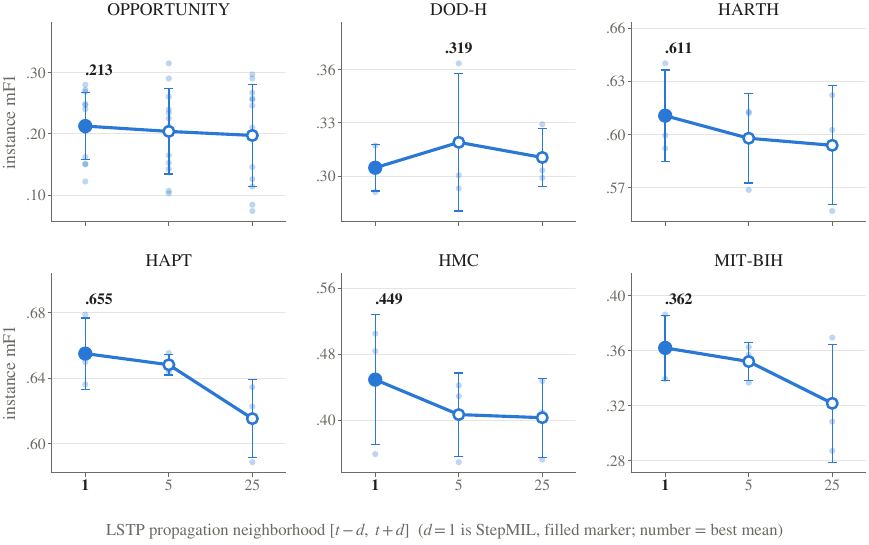}
\caption{Instance macro-F1 of StepMIL against the LSTP neighborhood $[t-d,t+d]$. The filled marker ($d=1$) is StepMIL. Dots are runs, lines join the means and bars show $\pm1$ standard deviation. The number marks the best mean on each dataset, and the $y$-axis range differs across panels. \textsc{Dod-H} uses the bags labeled by one scorer.}
\label{fig:app-neighborhood}
\end{figure}

\paragraph{Propagation neighborhood.}
LSTP passes targets only between adjacent timesteps. To test a wider neighborhood, we replace $\mathcal{N}_t$ in Eq.~\ref{eq:method:propagated_target} by $\{t-d,\ldots,t+d\}\cap\{1,\ldots,T\}$ for $d=5$ and $d=25$. Each pair $(j,t)$ keeps its source reliability $r_j$ and edge affinity $e_{j,t}$, and every other setting of StepMIL is unchanged. The setting $d=1$ therefore corresponds to StepMIL. As in the selection-budget experiment, \textsc{Dod-H} uses the bags labeled by one scorer. Table~\ref{tab:app-neighborhood} and Figure~\ref{fig:app-neighborhood} report the results. Averaged over the six datasets, instance macro-F1 is $.432$ with $d=1$, $.421$ with $d=5$ and $.407$ with $d=25$. Both wider neighborhoods are lower than $d=1$ on five of the six datasets, all except \textsc{Dod-H}. The initial targets of adjacent timesteps are already similar. A wider neighborhood therefore adds little information, while it makes it more likely that a target crosses a class boundary.

\begin{table}[!htbp]
\centering
\caption{StepMIL with a wider LSTP neighborhood. $d=1$ is StepMIL, and $d=5$ and $d=25$ propagate targets among all timesteps in $[t-d,t+d]$. Every cell is the mean\,$\pm$\,standard deviation over runs (12 on \textsc{Opportunity}, three seeds elsewhere). \textsc{Dod-H} uses the bags labeled by one scorer. $\kappa$ is the foreground variant on \textsc{Opportunity} and \textsc{Hapt}. \textbf{Bold} marks the best of the three on each dataset.}
\label{tab:app-neighborhood}
\small
\setlength{\tabcolsep}{4pt}
\begin{tabular}{l ccc ccc}
\toprule
& \multicolumn{3}{c}{instance macro-F1} & \multicolumn{3}{c}{$\kappa$} \\
\cmidrule(lr){2-4}\cmidrule(lr){5-7}
Dataset & $d=1$ & $d=5$ & $d=25$ & $d=1$ & $d=5$ & $d=25$ \\
\midrule
\textsc{Opportunity} & \bms{.213}{.055} & \ms{.204}{.070} & \ms{.197}{.083} & \bms{.297}{.071} & \ms{.287}{.089} & \ms{.270}{.128} \\
\textsc{Dod-H} & \ms{.305}{.013} & \bms{.319}{.039} & \ms{.310}{.016} & \ms{.256}{.022} & \ms{.287}{.012} & \bms{.297}{.019} \\
\textsc{Harth} & \bms{.611}{.026} & \ms{.598}{.025} & \ms{.594}{.034} & \ms{.856}{.032} & \ms{.836}{.006} & \bms{.862}{.034} \\
\textsc{Hapt} & \bms{.655}{.022} & \ms{.648}{.006} & \ms{.615}{.024} & \bms{.860}{.019} & \ms{.855}{.011} & \ms{.845}{.009} \\
\textsc{Hmc} & \bms{.449}{.079} & \ms{.407}{.050} & \ms{.403}{.048} & \bms{.327}{.057} & \ms{.287}{.025} & \ms{.293}{.024} \\
\textsc{Mit-Bih} & \bms{.362}{.023} & \ms{.352}{.014} & \ms{.322}{.043} & \bms{.269}{.020} & \ms{.250}{.003} & \ms{.187}{.084} \\
\midrule
Average & \textbf{.432} & .421 & .407 & \textbf{.478} & .467 & .459 \\
\bottomrule
\end{tabular}
\end{table}

\FloatBarrier
\section{Single- and Multi-Class Bags}
\label{app:m-strata}

Table~\ref{tab:app-m} splits the test bags of each dataset by the number $m$ of foreground classes they contain and recomputes the instance-level metrics of Table~\ref{tab:main-comparison} on each part, with the same evaluation code and all trained models. In a bag with $m=1$, the bag-constrained target of LSTP is one-hot on the bag class, whereas in a bag with $m\geq2$ it has to separate co-occurring classes. Single-class bags account for 5\% (\textsc{Hmc}) to 62\% (\textsc{Mit-Bih}) of the test bags. On bags with $m\geq2$, StepMIL attains the highest macro-F1 on four datasets, ties on \textsc{Harth}, and attains the highest $\kappa$ on all five. The gains in Table~\ref{tab:main-comparison} therefore do not come from single-class bags alone. Bags that contain only background are excluded from both parts. \textsc{Dod-H} is omitted, since 96\% of its bags contain at least two sleep stages and the split would leave its results essentially unchanged.

\begin{table}[!htbp]
\centering
\caption{Instance-level performance on single-class ($m=1$) and multi-class ($m\geq2$) test bags. ``Base'' is the highest value among MI-Net, ABMIL, Additive MIL, MILLET and TimeMIL in each cell, and \textbf{bold} marks the higher of the two. $\kappa$ is the foreground variant on \textsc{Opportunity} and \textsc{Hapt}.}
\label{tab:app-m}
\small
\begin{tabular}{l c cc cc cc}
\toprule
& & \multicolumn{2}{c}{mF1, $m=1$} & \multicolumn{2}{c}{mF1, $m\geq2$} & \multicolumn{2}{c}{$\kappa$, $m\geq2$} \\
\cmidrule(lr){3-4}\cmidrule(lr){5-6}\cmidrule(lr){7-8}
Dataset & $m=1$ bags & StepMIL & Base & StepMIL & Base & StepMIL & Base \\
\midrule
\textsc{Opportunity} & 8\% & \textbf{.079} & .049 & \textbf{.216} & .127 & \textbf{.300} & .246 \\
\textsc{Harth} & 55\% & \textbf{.430} & .424 & \textbf{.604} & \textbf{.604} & \textbf{.734} & .724 \\
\textsc{Hapt} & 21\% & \textbf{.245} & .176 & \textbf{.643} & .572 & \textbf{.837} & .762 \\
\textsc{Hmc} & 5\% & \textbf{.331} & .326 & \textbf{.443} & .372 & \textbf{.315} & .234 \\
\textsc{Mit-Bih} & 62\% & \textbf{.241} & .195 & \textbf{.389} & .324 & \textbf{.337} & .134 \\
\bottomrule
\end{tabular}
\end{table}

\FloatBarrier
\section{Comparison with Dense Supervision}
\label{app:dense}

\begin{figure}[!htbp]
\centering
\includegraphics[width=0.85\textwidth]{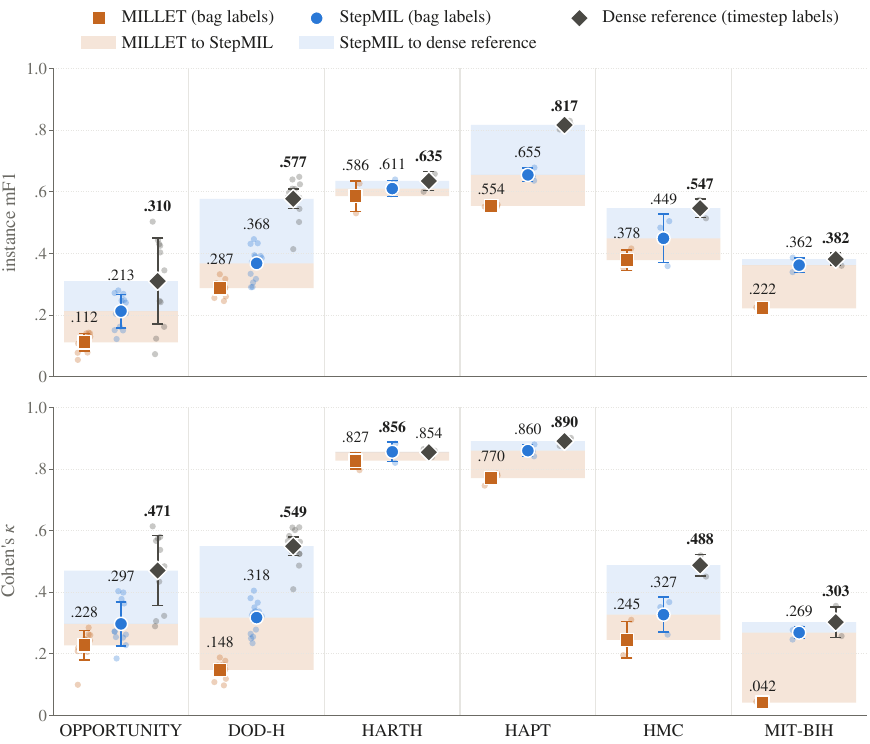}
\caption{Instance macro-F1 (top) and $\kappa$ (bottom) of MILLET, StepMIL and the dense reference. MILLET and StepMIL are trained with bag labels, and the dense reference with timestep labels. The orange band spans the MILLET mean to the StepMIL mean, and the blue band spans the StepMIL mean to the mean of the dense reference. Light dots are runs, large markers are means and bars show $\pm1$ standard deviation, on \textsc{Dod-H} over the three seed means. Bold numbers mark the highest mean on each dataset.}
\label{fig:app-dense}
\end{figure}

To quantify the benefit of timestep labels, we train the shared encoder with a linear per-timestep classifier on the timestep labels of the training bags. On \textsc{Opportunity} and \textsc{Hapt}, this classifier has one additional output for background, because the timestep labels mark it. On \textsc{Dod-H}, the classifier learns the stages of the scorer whose annotation defines the bag labels. Splits, training budget, batch size and checkpoint selection are those of Table~\ref{tab:main-comparison}. Table~\ref{tab:app-dense} and Figure~\ref{fig:app-dense} compare this dense reference with StepMIL. The dense reference attains a higher instance macro-F1 on all six datasets. StepMIL attains a higher bag mAP on \textsc{Dod-H} and \textsc{Hapt}, a higher accuracy on \textsc{Harth} and \textsc{Mit-Bih}, and a higher $\kappa$ on \textsc{Harth}. Figure~\ref{fig:app-dense} also shows MILLET~\citep{early2024inherently} from Table~\ref{tab:main-comparison}. On every dataset, StepMIL is closer to the dense reference than MILLET in both instance macro-F1 and $\kappa$. The difference between the two depends on how many classes share a bag. The absolute $\kappa$ difference is below $.04$ on \textsc{Harth}, \textsc{Hapt} and \textsc{Mit-Bih}, whose bags contain at most 2.3 classes on average. It is at least $.16$ on \textsc{Opportunity}, \textsc{Dod-H} and \textsc{Hmc}, whose bags contain at least 3.1.

\begin{table}[!htbp]
\centering
\caption{StepMIL (bag labels) and the dense reference (timestep labels) with the same encoder and protocol. Every cell is the mean\,$\pm$\,standard deviation over runs, aggregated as in Table~\ref{tab:main-comparison}. Accuracy and $\kappa$ are the foreground variants on \textsc{Opportunity} and \textsc{Hapt}.}
\label{tab:app-dense}
\small
\begin{tabular}{l l cccc}
\toprule
Dataset & Model & bag mAP & acc & mF1 & $\kappa$ \\
\midrule
\textsc{Opportunity} & StepMIL & \ms{.707}{.084} & \ms{.349}{.075} & \ms{.213}{.055} & \ms{.297}{.071} \\
 & Dense & \ms{.760}{.106} & \ms{.519}{.100} & \ms{.310}{.140} & \ms{.471}{.113} \\
\textsc{Dod-H} & StepMIL & \ms{.924}{.006} & \ms{.573}{.013} & \ms{.368}{.011} & \ms{.318}{.014} \\
 & Dense & \ms{.898}{.006} & \ms{.702}{.016} & \ms{.577}{.032} & \ms{.549}{.029} \\
\textsc{Harth} & StepMIL & \ms{.852}{.072} & \ms{.899}{.010} & \ms{.611}{.026} & \ms{.856}{.032} \\
 & Dense & \ms{.867}{.061} & \ms{.896}{.004} & \ms{.635}{.031} & \ms{.854}{.014} \\
\textsc{Hapt} & StepMIL & \ms{.955}{.010} & \ms{.880}{.016} & \ms{.655}{.022} & \ms{.860}{.019} \\
 & Dense & \ms{.919}{.012} & \ms{.906}{.011} & \ms{.817}{.014} & \ms{.890}{.013} \\
\textsc{Hmc} & StepMIL & \ms{.916}{.024} & \ms{.494}{.033} & \ms{.449}{.079} & \ms{.327}{.057} \\
 & Dense & \ms{.933}{.035} & \ms{.604}{.023} & \ms{.547}{.030} & \ms{.488}{.035} \\
\textsc{Mit-Bih} & StepMIL & \ms{.497}{.034} & \ms{.864}{.045} & \ms{.362}{.023} & \ms{.269}{.020} \\
 & Dense & \ms{.560}{.016} & \ms{.821}{.039} & \ms{.382}{.019} & \ms{.303}{.049} \\
\bottomrule
\end{tabular}
\end{table}

\FloatBarrier
\section{Background Timesteps}
\label{app:background}

\textsc{Opportunity} and \textsc{Hapt} contain background timesteps that belong to no class. Every method without a background output decides background by the fixed threshold of Appendix~\ref{app:datasets}. Figure~\ref{fig:app-background} reports the background F1 on the test bags, with background as the positive class. StepMIL attains $.793$ on \textsc{Opportunity} and $.498$ on \textsc{Hapt}, higher than every MIL baseline. Table~\ref{tab:app-background-omega} reports the mean LSTP weight $\omega_t$ of Eq.~\ref{eq:method:target_weight} on the background and foreground timesteps of all bags. Background timesteps receive a 9 to 15\% lower weight than foreground timesteps. This holds in 10 of the 12 models on \textsc{Opportunity} and in all three on \textsc{Hapt}, on both the training and the test bags.

\begin{figure}[!htbp]
\centering
\includegraphics[width=0.85\textwidth]{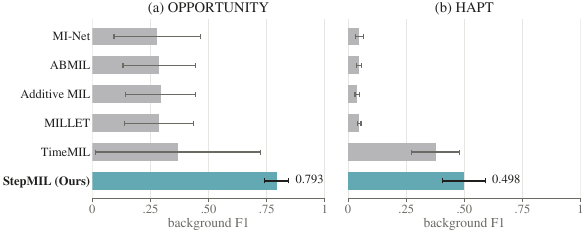}
\caption{Background F1 on the test bags of \textsc{Opportunity} (a) and \textsc{Hapt} (b), mean\,$\pm$\,standard deviation over runs (12 on \textsc{Opportunity}, three seeds on \textsc{Hapt}). ABMIL is read out by its class-wise decomposition, as in Table~\ref{tab:main-comparison}.}
\label{fig:app-background}
\end{figure}

\begin{table}[!htbp]
\centering
\caption{Mean LSTP weight $\omega_t$ of StepMIL on background and foreground timesteps, mean\,$\pm$\,standard deviation over runs (12 on \textsc{Opportunity}, three seeds on \textsc{Hapt}). The last column divides the background mean by the foreground mean.}
\label{tab:app-background-omega}
\small
\begin{tabular}{l l ccc}
\toprule
Dataset & Bags & Background & Foreground & Ratio \\
\midrule
\textsc{Opportunity} & train & \ms{1.87}{0.43} & \ms{2.07}{0.28} & .91 \\
 & test & \ms{1.21}{0.26} & \ms{1.35}{0.34} & .89 \\
\textsc{Hapt} & train & \ms{2.34}{0.48} & \ms{2.61}{0.20} & .89 \\
 & test & \ms{2.16}{0.33} & \ms{2.55}{0.20} & .85 \\
\bottomrule
\end{tabular}
\end{table}

\FloatBarrier
\section{Additional Qualitative Results}
\label{app:qualitative}

\begin{figure}[!htbp]
\centering
\includegraphics[width=\textwidth]{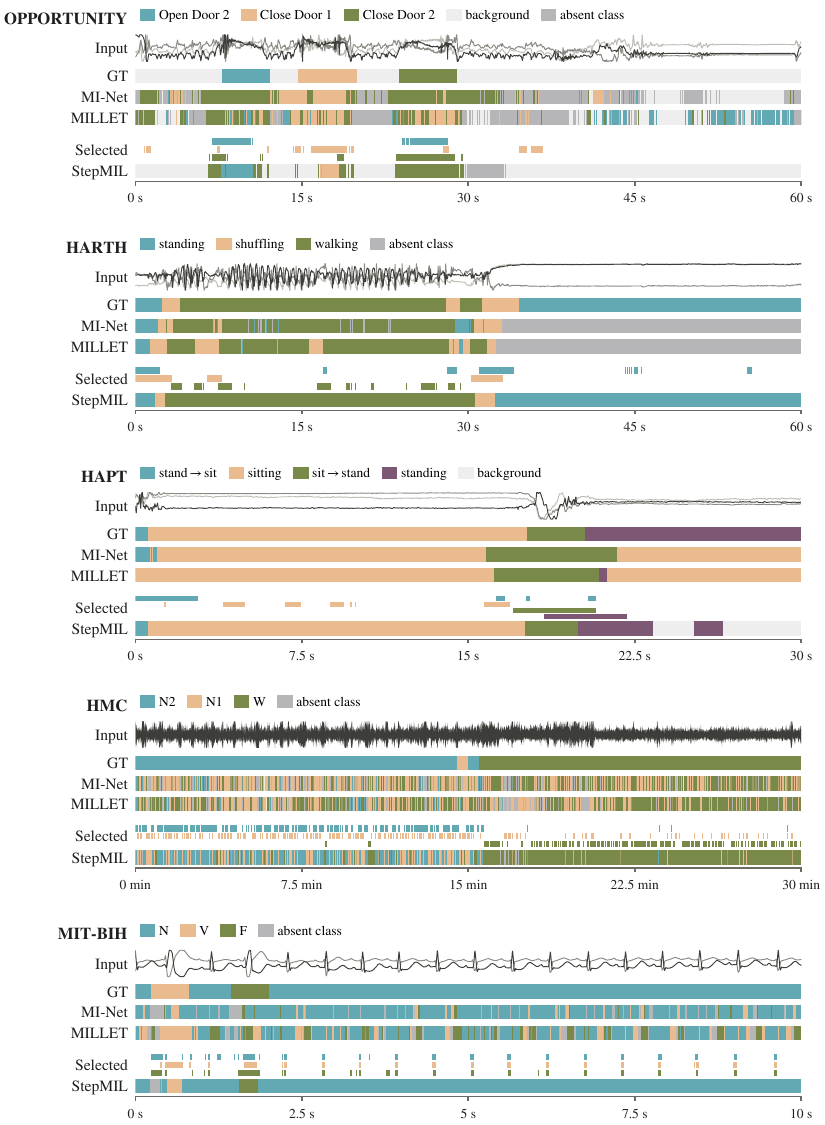}
\caption{Instance predictions on test bags from five datasets. The input row overlays the forearm accelerometer axes (\textsc{Opportunity}), the lower-back accelerometer axes (\textsc{Harth}), the smartphone accelerometer axes (\textsc{Hapt}), two EEG derivations (\textsc{Hmc}) and both ECG leads (\textsc{Mit-Bih}). Long signals are drawn as min--max envelopes. Background marks timesteps assigned to no foreground class, and gray marks predicted classes that do not occur in the bag.}
\label{fig:app-qualitative}
\end{figure}

Figure~\ref{fig:app-qualitative} extends Figure~\ref{fig:qualitative} to five datasets, including sleep staging on \textsc{Hmc}, where predictions at the resolution of individual samples remain partly fragmented for every method.

\FloatBarrier
\section{Paired Comparison with Baselines}
\label{app:paired}

Every baseline is trained with the same seeds as StepMIL, so the results are paired by seed. The folds of \textsc{Opportunity} and the scorers of \textsc{Dod-H} share recordings and are not independent. Their results are therefore first averaged within each seed, as in Table~\ref{tab:main-comparison}, which leaves 18 (dataset, seed) units per comparison. ISSF is evaluated on three datasets (Table~\ref{tab:wstal-comparison}) and has 9 units. For each baseline and metric, a one-sided Wilcoxon signed-rank test over these units tests whether StepMIL is higher. The Holm correction is applied over the 20 comparisons (10 baselines and two metrics). Table~\ref{tab:app-paired} reports the mean difference over datasets with a 95\% confidence interval from a two-level bootstrap over datasets and over seeds within each dataset. The mean differences in instance macro-F1 and $\kappa$ are positive against every baseline. All 20 corrected $p$-values are at most $.004$, and every interval lies above zero. The test pools the units of all datasets. On each dataset, the mean difference is positive against every baseline in both metrics.

\begin{table}[!htbp]
\centering
\caption{Paired comparison of StepMIL with each baseline, with the read-out of Tables~\ref{tab:main-comparison} and~\ref{tab:wstal-comparison}. A difference is StepMIL minus the baseline, averaged over datasets, with its 95\% bootstrap confidence interval. $p$ is the one-sided Wilcoxon signed-rank $p$-value after Holm correction over the 20 comparisons. $\kappa$ is the foreground variant on \textsc{Opportunity} and \textsc{Hapt}. The upper block lists the MIL baselines of Table~\ref{tab:main-comparison}, the lower block the WS-TAL methods of Table~\ref{tab:wstal-comparison}.}
\label{tab:app-paired}
\small
\begin{tabular}{l cc cc}
\toprule
& \multicolumn{2}{c}{instance macro-F1} & \multicolumn{2}{c}{$\kappa$} \\
\cmidrule(lr){2-3}\cmidrule(lr){4-5}
Baseline & difference [95\% CI] & $p$ & difference [95\% CI] & $p$ \\
\midrule
MI-Net & $+.083$ [$+.060$, $+.105$] & $7.6{\times}10^{-5}$ & $+.117$ [$+.075$, $+.162$] & $7.6{\times}10^{-5}$ \\
ABMIL & $+.088$ [$+.046$, $+.129$] & $2.3{\times}10^{-4}$ & $+.114$ [$+.056$, $+.176$] & $1.5{\times}10^{-4}$ \\
Additive MIL & $+.086$ [$+.046$, $+.122$] & $2.3{\times}10^{-4}$ & $+.116$ [$+.058$, $+.177$] & $2.3{\times}10^{-4}$ \\
MILLET & $+.086$ [$+.051$, $+.118$] & $1.9{\times}10^{-4}$ & $+.111$ [$+.058$, $+.170$] & $2.3{\times}10^{-4}$ \\
TimeMIL & $+.322$ [$+.217$, $+.438$] & $7.6{\times}10^{-5}$ & $+.417$ [$+.283$, $+.585$] & $7.6{\times}10^{-5}$ \\
\midrule
W-TALC & $+.105$ [$+.063$, $+.150$] & $7.6{\times}10^{-5}$ & $+.155$ [$+.093$, $+.226$] & $7.6{\times}10^{-5}$ \\
BaS-Net & $+.231$ [$+.134$, $+.321$] & $7.6{\times}10^{-5}$ & $+.294$ [$+.181$, $+.404$] & $7.6{\times}10^{-5}$ \\
UM & $+.279$ [$+.189$, $+.376$] & $7.6{\times}10^{-5}$ & $+.391$ [$+.246$, $+.545$] & $7.6{\times}10^{-5}$ \\
ACM-Net & $+.246$ [$+.174$, $+.321$] & $7.6{\times}10^{-5}$ & $+.238$ [$+.180$, $+.294$] & $7.6{\times}10^{-5}$ \\
ISSF & $+.147$ [$+.115$, $+.178$] & $3.9{\times}10^{-3}$ & $+.165$ [$+.139$, $+.190$] & $3.9{\times}10^{-3}$ \\
\bottomrule
\end{tabular}
\end{table}

%% file: table/wstal_table.tex
\providecommand{\stdfont}[1]{{\scriptsize #1}}
\providecommand{\ms}[2]{#1\,\stdfont{$\pm$#2}}
\providecommand{\bms}[2]{\textbf{#1}\,\stdfont{$\pm$#2}}
\providecommand{\ums}[2]{\underline{#1}\,\stdfont{$\pm$#2}}
\providecommand{\run}{$\cdots$}
\providecommand{\notm}{---}

\begin{table*}[t]
\centering
\caption{%
  Additional comparison with WS-TAL methods adapted to time series (Appendix~\ref{app:wstal}). StepMIL is repeated from Table~\ref{tab:main-comparison}. Every cell is the mean\,$\pm$\,standard deviation, aggregated as in Table~\ref{tab:main-comparison}. \textbf{Bold} marks the best value in a column and
  \underline{underline} the second-best. ISSF is not evaluated on \textsc{Dod-H}, \textsc{Hmc} and \textsc{Mit-Bih} (\notm), where the cost of its quadratic attention is prohibitive.}
\label{tab:wstal-comparison}
\setlength{\tabcolsep}{3.2pt}
\renewcommand{\arraystretch}{1.15}
\footnotesize

\resizebox{\textwidth}{!}{%
\begin{tabular}{l cccc cccc cccc}
\toprule
\multirow{2}{*}{Method}
  & \multicolumn{4}{c}{OPPORTUNITY}
  & \multicolumn{4}{c}{DOD-H}
  & \multicolumn{4}{c}{HARTH} \\
\cmidrule(lr){2-5}\cmidrule(lr){6-9}\cmidrule(lr){10-13}
  & bag mAP & fg acc & inst mF1 & $\kappa$
  & bag mAP & inst acc & inst mF1 & $\kappa$
  & bag mAP & inst acc & inst mF1 & $\kappa$ \\
\midrule
\rowcolor{gray!15}\multicolumn{13}{l}{\textit{WS-TAL, adapted to time series}} \\
W-TALC \tiny{2018}
  & \ms{.487}{.121} & \ms{.287}{.081} & \ms{.142}{.063} & \ms{.223}{.080}
  & \ums{.888}{.005} & \ms{.417}{.041} & \ums{.286}{.022} & \ums{.144}{.030}
  & \ums{.765}{.012} & \ums{.820}{.015} & \ums{.491}{.029} & \ums{.756}{.018} \\
BaS-Net \tiny{2020}
  & \ms{.417}{.058} & \ums{.295}{.079} & \ums{.161}{.061} & \ums{.239}{.081}
  & \ms{.850}{.011} & \ums{.498}{.000} & \ms{.133}{.000} & \ms{.000}{.000}
  & \ms{.708}{.021} & \ms{.557}{.034} & \ms{.289}{.023} & \ms{.336}{.066} \\
UM \tiny{2021}
  & \ms{.415}{.071} & \ms{.158}{.053} & \ms{.050}{.013} & \ms{.084}{.038}
  & \ms{.850}{.007} & \ms{.245}{.008} & \ms{.197}{.011} & \ms{.050}{.004}
  & \ms{.651}{.013} & \ms{.324}{.049} & \ms{.204}{.013} & \ms{.210}{.041} \\
ACM-Net \tiny{2021}
  & \ms{.440}{.067} & \ms{.150}{.045} & \ms{.052}{.005} & \ms{.076}{.053}
  & \ms{.759}{.012} & \ms{.368}{.158} & \ms{.104}{.035} & \ms{.000}{.000}
  & \ms{.635}{.084} & \ms{.797}{.048} & \ms{.411}{.095} & \ms{.721}{.071} \\
ISSF \tiny{2024}
  & \ums{.519}{.062} & \ms{.211}{.060} & \ms{.099}{.027} & \ms{.144}{.062}
  & \notm & \notm & \notm & \notm
  & \ms{.677}{.041} & \ms{.775}{.053} & \ms{.458}{.012} & \ms{.701}{.062} \\
\midrule
\textbf{StepMIL (Ours)}
  & \bms{.707}{.084} & \bms{.349}{.075} & \bms{.213}{.055} & \bms{.297}{.071}
  & \bms{.924}{.006} & \bms{.573}{.013} & \bms{.368}{.011} & \bms{.318}{.014}
  & \bms{.852}{.072} & \bms{.899}{.010} & \bms{.611}{.026} & \bms{.856}{.032} \\
\bottomrule
\end{tabular}
}
\vspace{2.2mm}

\resizebox{\textwidth}{!}{%
\begin{tabular}{l cccc cccc cccc}
\toprule
\multirow{2}{*}{Method}
  & \multicolumn{4}{c}{HAPT}
  & \multicolumn{4}{c}{HMC}
  & \multicolumn{4}{c}{MIT-BIH} \\
\cmidrule(lr){2-5}\cmidrule(lr){6-9}\cmidrule(lr){10-13}
  & bag mAP & fg acc & inst mF1 & $\kappa$
  & bag mAP & inst acc & inst mF1 & $\kappa$
  & bag mAP & inst acc & inst mF1 & $\kappa$ \\
\midrule
\rowcolor{gray!15}\multicolumn{13}{l}{\textit{WS-TAL, adapted to time series}} \\
W-TALC \tiny{2018}
  & \ms{.901}{.019} & \ms{.639}{.090} & \ums{.494}{.059} & \ms{.578}{.105}
  & \ms{.869}{.006} & \ms{.313}{.029} & \ums{.288}{.031} & \ums{.109}{.030}
  & \ums{.493}{.008} & \ms{.824}{.025} & \ums{.327}{.009} & \ums{.191}{.018} \\
BaS-Net \tiny{2020}
  & \ms{.881}{.012} & \ms{.606}{.041} & \ms{.323}{.029} & \ms{.539}{.049}
  & \ms{.860}{.015} & \ums{.342}{.000} & \ms{.102}{.000} & \ms{.000}{.000}
  & \ms{.436}{.039} & \bms{.883}{.004} & \ms{.265}{.007} & \ms{.047}{.012} \\
UM \tiny{2021}
  & \ms{.885}{.015} & \ms{.256}{.043} & \ms{.187}{.018} & \ms{.164}{.047}
  & \ums{.875}{.006} & \ms{.249}{.032} & \ms{.211}{.010} & \ms{.060}{.008}
  & \ms{.451}{.033} & \ms{.177}{.002} & \ms{.135}{.005} & \ms{.013}{.005} \\
ACM-Net \tiny{2021}
  & \ms{.891}{.017} & \ms{.694}{.016} & \ms{.342}{.039} & \ms{.643}{.018}
  & \ms{.734}{.007} & \ms{.164}{.032} & \ms{.056}{.010} & \ms{.000}{.000}
  & \ms{.448}{.009} & \ms{.590}{.441} & \ms{.219}{.116} & \ms{.061}{.047} \\
ISSF \tiny{2024}
  & \ums{.916}{.006} & \ums{.717}{.007} & \ms{.481}{.031} & \ums{.672}{.008}
  & \notm & \notm & \notm & \notm
  & \notm & \notm & \notm & \notm \\
\midrule
\textbf{StepMIL (Ours)}
  & \bms{.955}{.010} & \bms{.880}{.016} & \bms{.655}{.022} & \bms{.860}{.019}
  & \bms{.916}{.024} & \bms{.494}{.033} & \bms{.449}{.079} & \bms{.327}{.057}
  & \bms{.497}{.034} & \ums{.864}{.045} & \bms{.362}{.023} & \bms{.269}{.020} \\
\bottomrule
\end{tabular}
}
\end{table*}